\documentclass[11pt]{article}
\usepackage{manta_report}
\title{MANTA: Medical Answers, Natively from Text And images}
\author{Max Van Puyvelde, Marija Pizurica, Ibrahim Gulluk, Wim Van Criekinge, Olivier Gevaert}
\date{\today}
\begin{document}
\begin{titlepage}
\begin{center}
\vspace*{0.6cm}
\IfFileExists{figures/logos/stanford_medicine.pdf}{\includegraphics[height=1.6cm]{figures/logos/stanford_medicine.pdf}}{{\sffamily\large\color{cardinal}\textbf{Stanford Medicine} \textbar\ Gevaert Lab}}\\[1.5cm]
{\sffamily\bfseries\Huge MANTA}\\[0.35cm]
{\sffamily\bfseries\LARGE Medical Answers, Natively from Text And images}\\[0.5cm]
{\sffamily\Large\color{stone} Technical Report}\\[1.3cm]
{\sffamily\large Max Van Puyvelde\textsuperscript{1,2,*}, Marija Pizurica\textsuperscript{1,*}, Ibrahim Gulluk\textsuperscript{1,*}, Wim Van Criekinge\textsuperscript{2}, Olivier Gevaert\textsuperscript{1}}\\[0.35cm]
{\sffamily\normalsize \textsuperscript{1}Division of Computational Medicine, Department of Medicine, Stanford University}\\[0.1cm]
{\sffamily\normalsize \textsuperscript{2}Department of Mathematical Modelling, Statistics \& Bioinformatics, Ghent University}\\[0.15cm]
{\sffamily\small\color{stone} \textsuperscript{*}Equal contribution}\\[0.3cm]
{\sffamily\large \today}\\[1.2cm]
\begin{minipage}{0.88\textwidth}
\small
\textbf{\sffamily Abstract.}
Medical AI systems routinely face decisions over a closed set of answers, such as whether an abnormal finding is present or which diagnosis
fits a case. Generative language models, however, answer such questions in free text that must be parsed, and they lack the calibrated
confidence needed to handle uncertain cases. We address both limitations with \manta, a family of multimodal decision models. \manta{} takes a
case (text, images, or both) with its structured questions and returns a calibrated probability for each answer option in one forward pass,
with no text generation. \manta{} is trained on 8.5 million decision requests converted from public datasets spanning most medical imaging
modalities, physiological signals, and clinical text. We release two open-weight models, \mantab{} and \mantas, the latter of which runs on a
single 16\,GB GPU. On held-out test data of its training sources, \mantab{} and \mantas{} answer 87.8\,\% and 87.3\,\% of the medical questions correctly, compared with
71.2\,\% for the best general decision model, and their probabilities are well calibrated (expected calibration error 0.021 for \mantab). Both
also outperform the frontier language models we compared. To assess its clinical value in practice, we integrated \manta{} into ten published
agentic medical systems, delegating to it the discrete decisions otherwise made by the language model (such as tool selection and final-answer
selection). Without any fine-tuning, \manta{} improved nine of the ten systems, reducing language model usage by up to 82\,\% and raising
final-answer accuracy by 4 to 37 percentage points. With \manta, we establish calibrated decision models as a practical enabling technology for medical AI,
as standalone predictors across modalities and as decision layers in agentic systems.
\end{minipage}\\[1.0cm]
{\small\sffamily\color{stone} Models: \url{https://huggingface.co/gevaertlab/MANTA-27B} \quad \url{https://huggingface.co/gevaertlab/MANTA-4B}}
\end{center}
\end{titlepage}

\tableofcontents
\clearpage
\section{Introduction}\label{sec:introduction}

Many steps in medical data work are decisions over a known set of answers, such as which modality an image shows, whether a fracture is
visible, which diagnosis fits a case or what grade a lesion has. Task-specific classifiers answer such questions quickly, but each of them
covers only a single label set. Generative vision-language models, in contrast, accept any question, but they answer with text that must be
parsed, provide no usable probability, and pay for every generated token. \emph{Decision models}~\citep{clef2026,typesafe_jev,openai_decisions}
combine the strengths of both: they read a case together with a list of typed questions and their options, and return a probability for every
option in a single forward pass. However, the decision models available to date are trained on general data.

Here, we present \manta{} (Medical Answers, Natively from Text And images), a family of multimodal decision models that answer structured
medical questions with calibrated probabilities. \manta{} is trained on 8.5 million decision requests converted from public data, which cover
most medical imaging modalities, physiological signals and clinical text. We release two models with open weights under the Apache 2.0
licence, \mantab{} and \mantas.\footnote{\url{https://huggingface.co/gevaertlab/MANTA-27B}, \url{https://huggingface.co/gevaertlab/MANTA-4B}.}
In the remainder of this report, we describe the model (Section~\ref{sec:model}), the training data and its conversion
(Section~\ref{sec:data}), the training recipe (Section~\ref{sec:training}) and the evaluation (Section~\ref{sec:evaluation}), before placing
\manta{} inside ten published agentic medical systems (Section~\ref{sec:agentic}).

\section{Model}\label{sec:model}

\subsection{Request and response}\label{sec:model-request}

A request consists of a \emph{state}, which describes the case as a string or any JSON value, optional \emph{images}, and 1 to 64
\emph{questions}. Each question has an id, a type, an instruction and its answer options, and is of one of three types:
\begin{itemize}
\item \texttt{choice}: one of several named options, each with an id and an optional description;
\item \texttt{noul}: yes or no;
\item \texttt{score}: ordered levels, lowest first.
\end{itemize}
A single forward pass returns a probability for every option of every question in the request, and no text is generated. A prompt holds at
most 4,096 tokens and an image at most 1,024 tokens ($32\times32$ pixels per token). If the state is too long, it is truncated at the end,
whereas questions and options are never truncated.

The request is serialised as a single plain-text prompt, which contains the images, the state and then one block per question with its id,
type, instruction and one line per option (Appendix~\ref{app:prompt}). Both the prompt format and the design of the head follow
Clef~\citep{clef2026}, with one change. The released Clef code sorts the options of a \texttt{choice} question by id, which in medical label
sets places frequent answers at fixed positions. \manta{} therefore presents the options in a random order during training and in a fixed
random order per request during evaluation.

\subsection{Architecture}\label{sec:model-backbone}

\begin{figure}[!htb]
\centering
\includegraphics[width=0.92\textwidth]{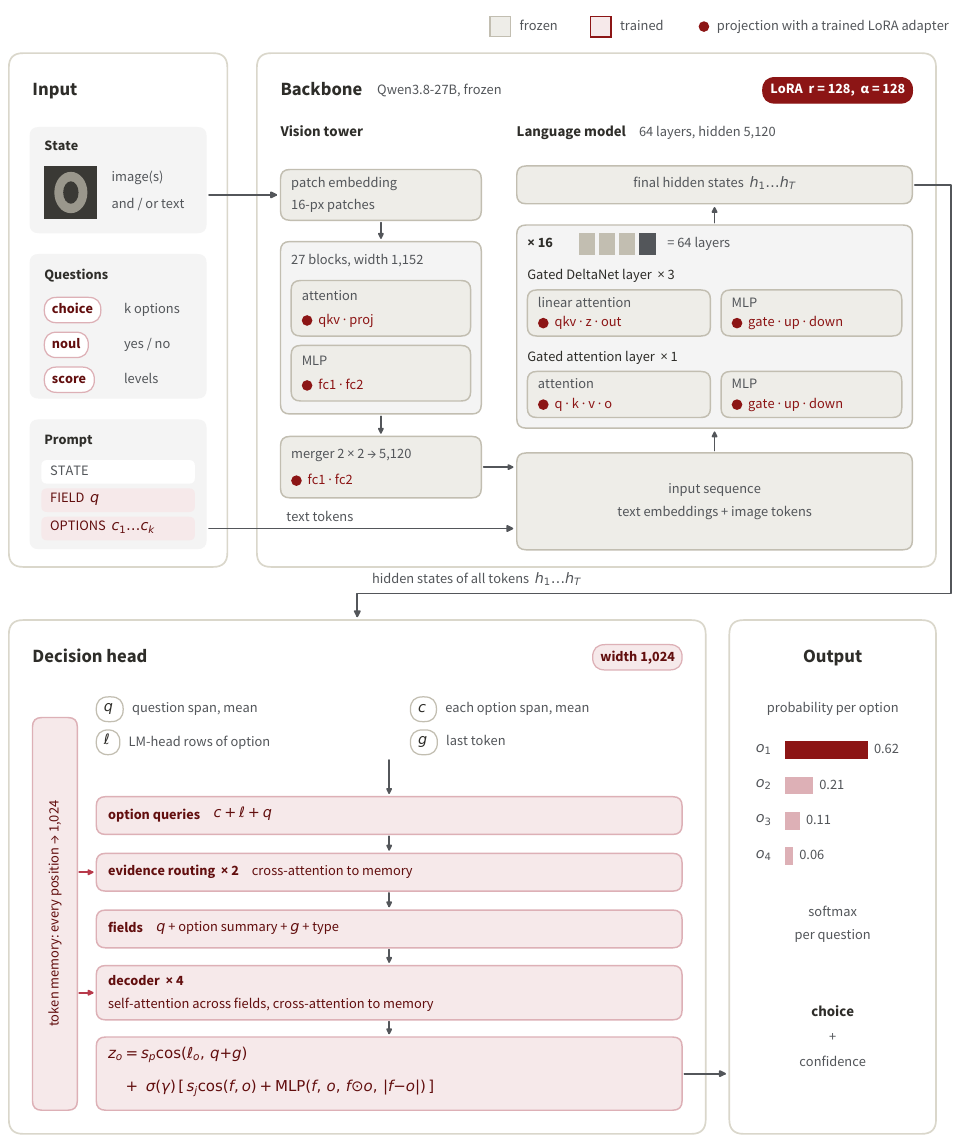}
\caption{\textbf{The \manta{} model (\mantab{} shown).} The backbone is frozen, with LoRA adapters on the marked projections of both towers.
The decision head reads the final hidden states of all tokens and returns one softmax per question.}
\label{fig:architecture}
\end{figure}

\paragraph{Backbone.} Both backbones are Qwen vision-language models~\citep{qwen38} (Table~\ref{tab:family}). The vision tower divides each
image into 16-pixel patches and merges each $2\times2$ group of patch features into a single image token. The language model then reads the
image and text tokens as one sequence, with layers that repeat a unit of three Gated DeltaNet layers (linear
attention)~\citep{yang2025gateddeltanet} and one gated attention layer. We keep the backbone weights frozen and train LoRA
adapters~\citep{hu2021lora} of rank 128 ($\alpha=128$) on the attention and MLP projections of every language layer, every vision block and
the merger. In the released checkpoints, these adapters are merged into the backbone weights.

\begin{table}[!htb]
\centering\footnotesize\sffamily
\caption{\textbf{The two releases.} Latency: median per request on one H100 at batch size 1, medical requests
(Section~\ref{sec:eval-latency}).}\label{tab:family}
\begin{tabular}{@{}L{5.2cm}R{4.2cm}R{4.2cm}@{}}
\toprule
 & \textbf{\mantab} & \textbf{\mantas}\\
\midrule
Backbone & Qwen3.8-27B & Qwen3.5-4B\\
Vision tower (blocks / width) & 27 / 1,152 & 24 / 1,024\\
Language model (layers / width) & 64 / 5,120 & 32 / 2,560\\
Trained parameters (adapters and head) & 1.06\,B & 0.41\,B\\
Released checkpoint (BF16) & 55.0\,GB & 10.6\,GB\\
GPU memory & about 60\,GB & about 16\,GB\\
Median latency & 148\,ms & 68\,ms\\
\bottomrule
\end{tabular}
\end{table}

\paragraph{Decision head.}\label{sec:model-head} The head (width 1,024, 16 attention heads) is trained from random weights and reads the
normalised final hidden states $h_1,\dots,h_T$ of the backbone. From these, it uses the \emph{token memory}, i.e., every $h_t$ projected to
the width of the head, the mean hidden state $q_i$ over the instruction of question $i$, the mean hidden state $c_{io}$ over the text of
option $o$, the mean $\ell_{io}$ of the backbone's output-embedding rows for the tokens of that option, and the hidden state $g$ of the last
token. The head then proceeds in three steps:
\begin{itemize}
\item \emph{Evidence routing.} Each option starts as a query built from $c_{io}$, $\ell_{io}$ and $q_i$, which two layers of cross-attention
      to the token memory turn into a routed option $u_{io}$.
\item \emph{Joint decoding.} Each question is represented as a field that combines the projected $q_i$, a weighted summary of its routed
      options, the projected $g$ and a type embedding. Four decoder layers, each with self-attention across the fields of the request and
      cross-attention to the token memory, produce one vector $f_i$ per question. Through the self-attention, the questions of a request are
      decided jointly.
\item \emph{Scoring.} The logit of option $o$ of question $i$ is the sum of a lexical prior and a gated joint score, with learned scales $s_p$
      and $s_j$ and gate $\gamma$:
\end{itemize}
\begin{equation}\label{eq:logit}
  z_{io} \;=\; s_p \cos\!\left(\ell_{io},\, q_i + g\right) \;+\; \sigma(\gamma)\,\Bigl( s_j \cos\!\left(f_i,\, u_{io}\right)
           + \mathrm{MLP}\bigl[f_i,\; u_{io},\; f_i \odot u_{io},\; |f_i - u_{io}|\bigr] \Bigr).
\end{equation}
Finally, a softmax over the logits of each question gives its probabilities.

\section{Data}\label{sec:data}

\subsection{Sources and cohort}\label{sec:data-sources}

\begin{figure}[!htb]
\centering
\includegraphics[width=\textwidth]{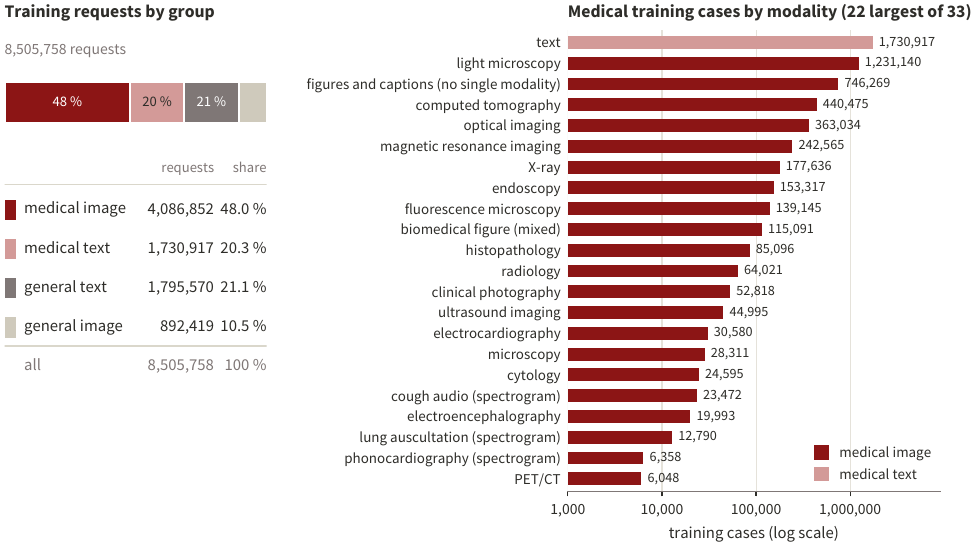}
\caption{\textbf{Training data.} Left: the training requests by group. Right: the medical training cases per modality (logarithmic axis).
``Figures and captions'' are images from the literature without one modality label.}
\label{fig:data}
\end{figure}

\manta{} is trained on 8,505,758 decision requests from 442 public sources (Figure~\ref{fig:data}), where each request is one case (an
image, a slice of a volume or a text) together with its questions. The sources fall into three groups:
\begin{itemize}
\item \emph{Medical images} (48.0\,\%): classification, detection and segmentation data sets, as well as figure-caption and visual question
      answering collections. 3D CT and MRI volumes are used as 2D slices and videos as single frames. Physiological signals are rendered as
      images, with 12-lead ECGs as plots, EEGs as traces, and heart sounds, lung sounds and cough recordings as log-mel spectrograms. Compound
      figures from the literature are excluded.
\item \emph{Medical text} (20.3\,\%, 57 sources): exam and textbook questions, research abstracts and claims, clinical-trial records, drug
      labels and reviews, adverse-event and device reports, and facts from biomedical knowledge bases.
\item \emph{General text and images} (21.1\,\% and 10.5\,\%): text classification and reasoning sets in many languages, and natural-image,
      satellite, chart and diagram sets.
\end{itemize}

\paragraph{Cohort selection.}\label{sec:data-cohort} The public sources differ in size by several orders of magnitude. To keep the largest
sources from dominating, we draw a single cohort with equal shares at each level of a hierarchy of task family, modality, source, task and
class. When a branch has fewer cases than its share, the remainder is redistributed to the other branches of that
level~\citep{xu2023metaclip,chung2023unimax}. In addition, at most 64 cases per class come from the same patient or volume. Over all splits,
the medical cohort contains 6,720,590 cases with 15,154,094 questions, and its training part comes from 326 data sets. On average, a request
has 820 prompt tokens (median 510).

\subsection{From annotations to decision questions}\label{sec:data-conversion}

Every request is converted from the original annotations of its source. We first map the labels of a release (e.g., table rows, label
files, folder names, boxes or masks) to canonical label strings, after which one of two converters writes the questions.

\paragraph{Rule converter (12.6 million medical questions).} The rule converter writes questions directly from structured labels:
\begin{itemize}
\item \texttt{choice} questions from any label set. For a label set with more than 24 classes, the question offers a seeded random menu of
      24 options that includes the correct class. The wrong options are never synonyms, broader terms or narrower terms of the correct class
      (e.g., \emph{neoplasm} next to \emph{adenocarcinoma}), so that exactly one option is correct.
\item \texttt{noul} questions from present/absent and true/false labels. For box and mask label sets that list every instance in the image,
      the converter additionally asks ``Is there a \emph{class} in the image?'' for each class.
\item \texttt{score} questions from ordered levels such as grades and stages (at most 10 levels), and from counts, which are binned into 0, 1,
      2, 3--4, 5--9, 10--19, 20--49 and 50 or more.
\item \emph{Regions.} A box or mask is written into the instruction as text coordinates on a 0--1000 scale
      (\texttt{\{"bbox\_2d": [x1, y1, x2, y2]\}} or \texttt{\{"point\_2d": [x, y]\}}), and the question asks for the class of that region.
      Nothing is drawn on the image.
\item \emph{Acquisition questions.} Where the source states how the image was acquired, the converter also asks for this as a \texttt{choice}
      question from a controlled vocabulary (imaging modality, sub-modality, body region, plane, CT window, MRI sequence, projection, stain or
      specimen).
\end{itemize}
We refer to the questions on the labels of a data set as \emph{task} questions, to distinguish them from the acquisition questions. Since the
acquisition questions are much easier, Section~\ref{sec:eval-kinds} reports the two kinds separately.

\paragraph{Language-model converter (2.6 million medical questions).} Figure captions and free-text answers describe an image
in words but come without a label set, so the rule converter cannot use them. For these sources, a language model (Qwen3.8-27B, Gemma~4 31B or
Claude Haiku~4.5) reads only the text and writes decision questions about the image it describes, each with its options and correct
answer. Two checks guard against questions that the text does not support. First, the generator must back each answer with a quotation from
the source text. Second, a different model then answers each question from the same text, and a question is kept only if both models choose
the same answer. Questions with one of a list of known problems (several images in one caption, hedged statements, or findings
that are not visible) are dropped. On 1,000 cases with hidden human labels (ROCOv2, MultiCaRe), the retained questions agree with the human
label in 82\,\% of the cases, or in 92\,\% when a narrower or broader term also counts as correct.

\paragraph{Requests.} Finally, the questions of one case are combined into a single request of at most 64 questions. Question ids are
neutral task names that do not contain the name of the data set (e.g., \texttt{disease} or \texttt{finding\_in\_box.box}).

\subsection{Splits}\label{sec:data-splits}

\begin{table}[!htb]
\centering\footnotesize\sffamily
\caption{\textbf{Splits.}}\label{tab:data-splits}
\begin{tabular}{@{}L{3.0cm}R{1.8cm}R{1.8cm}L{7.8cm}@{}}
\toprule
\textbf{Split} & \textbf{Requests} & \textbf{Questions} & \textbf{Content}\\
\midrule
Training & 8,505,758 & & 8,483,559 trained on, after the near-copy exclusion.\\
Development & 43,895 & 91,799 & Held-out groups of the training sources. Checkpoint selection.\\
In-domain test & 1,019,831 & 2,650,862 & Held-out groups of the training sources, and the official test splits of sources that have one.\\
Out-of-domain test & 185,388 & 639,286 & 20 whole data sets that no training used: 18 medical image sets (Table~\ref{tab:ood-kinds}), CIFAR-10, DynaSent.\\
\bottomrule
\end{tabular}
\end{table}

Cases are split by group, i.e., by patient, volume, slide or source paper, so that no group contributes to more than one split. In
addition, we searched all 6.17 million images for near copies across sources (perceptual hash, followed by a pixel correlation of at least
0.95), and left every training request with a near copy in an evaluation split out of training (22,199 requests). Finally, when one question
of a request reveals the answer to another (e.g., ``In this CT image, \ldots'' next to a modality question), that question is removed during
training.

\section{Training}\label{sec:training}

\paragraph{Objective.}\label{sec:train-objective} For a question with $K$ options, let $p$ be the softmax of the logits of
Equation~\ref{eq:logit} and $t$ the target distribution, which is one-hot for most questions and a vote distribution for some. The loss is a
sum of proper scoring rules, namely the cross-entropy, the Brier score~\citep{brier1950} and, for \texttt{score} questions, the ranked
probability score~\citep{epstein1969rps}:
\begin{equation}\label{eq:loss}
  \mathcal{L} \;=\; -\sum_{k} t_k \log p_k \;+\; \sum_{k} (p_k - t_k)^2
  \;+\; \mathbf{1}[\texttt{score}]\;\frac{1}{K-1}\sum_{k} (P_k - T_k)^2 ,
\end{equation}
where $P_k$ and $T_k$ are the cumulative sums of $p$ and $t$ over the ordered levels. We use no label smoothing. Every question carries the
same weight, and the loss of a batch is the mean over its questions.

\begin{figure}[!htb]
\centering
\includegraphics[width=\textwidth]{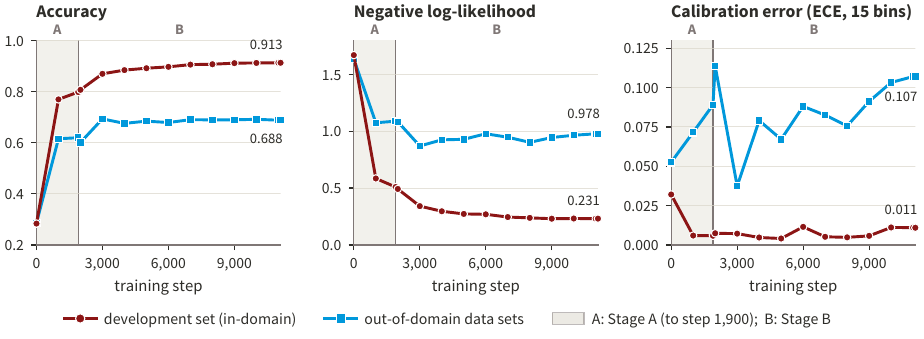}
\caption{\textbf{Learning curves of \mantab.} Development set (91,799 questions, in-domain) and out-of-domain data sets (639,286 questions),
evaluated every 1,000 steps. The vertical line is the change from Stage~A to Stage~B.}
\label{fig:curves}
\end{figure}

\paragraph{Two stages.}\label{sec:train-stages} Training proceeds in two stages (Table~\ref{tab:recipe}). Stage~A first trains only the
randomly initialised head on the frozen backbone, using the cross-entropy term. Stage~B then adds the LoRA adapters of both towers and trains
them together with the head on the full loss, for one pass over the training set. The released checkpoint is the last one of Stage~B (Figure~\ref{fig:curves}).

\begin{table}[!htb]
\centering\footnotesize\sffamily
\caption{\textbf{Training recipe.} The same for both releases, except the hardware rows.}\label{tab:recipe}
\begin{tabular}{@{}L{3.2cm}L{4.6cm}L{7.2cm}@{}}
\toprule
 & \textbf{Stage A} & \textbf{Stage B}\\
\midrule
Trained & decision head & decision head, LoRA on both towers\\
Loss & cross-entropy & cross-entropy $+$ Brier $+$ RPS\\
Steps & 1,900 & 9,200 (one pass)\\
Learning rate & head $1\times10^{-4}$ & head $1\times10^{-4}$, LoRA $7.5\times10^{-5}$\\
Schedule & \multicolumn{2}{L{12.0cm}@{}}{200 warm-up steps, then cosine decay; a new optimizer per stage}\\
Optimizer & \multicolumn{2}{L{12.0cm}@{}}{AdamW~\citep{loshchilov2019adamw}, weight decay 0.01 on matrices, gradient clipping at norm 1.0}\\
Batch & \multicolumn{2}{L{12.0cm}@{}}{1,048,576 prompt tokens per step (about 920 requests), packed by length}\\
Precision & \multicolumn{2}{L{12.0cm}@{}}{BF16 weights and activations, gradient checkpointing}\\
\midrule
Parallelism & \multicolumn{2}{L{12.0cm}@{}}{FSDP~\citep{zhao2023fsdp} over the 8 GPUs of a node; one replica per node, gradients averaged across nodes}\\
\midrule
\mantab{} & \multicolumn{2}{L{12.0cm}@{}}{8 nodes $\times$ 8 H100; about 1,800 GPU-hours}\\
\mantas{} & \multicolumn{2}{L{12.0cm}@{}}{4 nodes $\times$ 8 H100; about 600 GPU-hours}\\
\bottomrule
\end{tabular}
\end{table}

\paragraph{Augmentations.}\label{sec:train-augment} The augmentations of Table~\ref{tab:augment} are applied to a request whenever a
training batch is drawn. They force the model to read the options rather than rely on their position or id, and they teach it to use a
``none of these'' option (Section~\ref{sec:eval-calibration}).

\begin{table}[!htb]
\centering\footnotesize\sffamily
\caption{\textbf{Training-only augmentations.} Probabilities are per question.}\label{tab:augment}
\begin{tabular}{@{}L{3.6cm}L{1.8cm}L{9.0cm}@{}}
\toprule
\textbf{Augmentation} & \textbf{Probability} & \textbf{Effect}\\
\midrule
Question order & always & The questions of a request are shown in a random order.\\
Option order & always & The options of a \texttt{choice} question are shown in a random order.\\
Option ids & 0.5 & Each option id is replaced by a random code of 2 to 4 letters; the original id moves into the description.\\
``None of these'' as answer & 0.05 & The correct option is removed and ``none of these'' is added as the correct answer.\\
``None of these'' as wrong option & 0.15 & Otherwise, ``none of these'' is added as a wrong option.\\
Irrelevant option & 0.15 & One option from a fixed list of unrelated options is added as a wrong option.\\
Option subset & 0.10 & For a question with 4 or more options, a random part of the wrong options is removed.\\
\bottomrule
\end{tabular}
\end{table}
\newpage

\section{Evaluation}\label{sec:evaluation}

\subsection{Protocol}\label{sec:eval-protocol}

\paragraph{\manta-Bench.} \manta-Bench is the test split of Section~\ref{sec:data-splits} and consists of two parts. Its \emph{in-domain}
part holds held-out test groups of the sources that \manta{} was trained on, which every other model answers zero-shot. Its
\emph{out-of-domain} part holds whole data sets that were not used in any \manta{} training. We ran \manta{} and Clef with open weights on the
full split (Appendix~\ref{app:breakdown}, which also gives the result per modality). For the comparisons with API models, we used fixed
subsets of at most 200 requests per source for the decision models, and of at most 20 (medical) or 50 (general) requests per source for the
chat models. These comparison subsets include nine of the 18 medical out-of-domain data sets.

\paragraph{Public medical question sets.} In addition, we evaluated all models on the test splits of three groups of public medical question
sets, with the options in a fixed random order:
\begin{itemize}
\item \emph{Medical QA}: MedQA~\citep{jin2021medqa}, MedMCQA~\citep{pal2022medmcqa}, PubMedQA~\citep{jin2019pubmedqa} and
      HEAD-QA~\citep{vilares2019headqa}. \manta{} trained on their training splits.
\item \emph{Medical knowledge and reasoning}: the medical subjects of MMLU~\citep{hendrycks2021mmlu} and
      MedXpertQA-Text~\citep{zuo2025medxpertqa}. Not used in training.
\item \emph{Medical exam sets with images}: MedXpertQA-MM~\citep{zuo2025medxpertqa} and WorldMedQA-V~\citep{matos2024worldmedqav}. Not used
      in training.
\end{itemize}

\paragraph{Compared models.} We compared \manta{} with three groups of models (versions in Appendix~\ref{app:models}):
\begin{itemize}
\item \emph{Decision models}: 24 models behind a decisions API, among them Jev~\citep{typesafe_jev}, the OpenAI Decisions
      API~\citep{openai_decisions} and Clef~\citep{clef2026}, seven of which are text-only.
\item \emph{Clef with open weights}, which we ran on our GPUs with the \manta{} evaluation code. It shares the backbone, prompt and head design
      of \mantab{} but has no medical training.
\item \emph{Chat models}: GPT-6 Luna, Claude Sonnet 5.5 and Gemini 3.8 Flash through their APIs at the lowest reasoning setting, and
      MedGemma 27B~\citep{medgemma2025} on our GPUs. They received each request as a prompt with lettered options and answered with a JSON
      object.
\end{itemize}

\paragraph{Scoring.} A question counts as correct when the option with the highest probability is the target. Each table includes only the
questions that every model in that table answered, and intervals are 95\,\% bootstrap intervals over requests. We report the expected
calibration error with 15 equal-width bins of the top probability (ECE-15)~\citep{naeini2015ece} and the mean negative log-likelihood of the
target (NLL). Means over benchmarks give each benchmark equal weight.

\subsection{Summary}\label{sec:eval-summary}

\begin{table}[!htb]
\centering\footnotesize\sffamily
\caption{\textbf{Summary.} Accuracy in \% on the chat-comparison subsets; every model of a row answers the same questions. Rows 3 to 5: at
most 500 requests per benchmark, mean over the benchmarks of the row. Bold: best of the row. General row: drex-max is not ranked (it answered
54\,\% of the questions).}\label{tab:summary}
\begin{adjustbox}{max width=\textwidth}
\begin{tabular}{@{}L{3.9cm}rrrL{2.7cm}rrrr@{}}
\toprule
\textbf{Benchmark} & \textbf{$n$} & \textbf{\shortstack[r]{\manta\\-27B}} & \textbf{\shortstack[r]{\manta\\-4B}} & \textbf{Best other decision model} & \textbf{\shortstack[r]{Gemini\\3.8 Flash}} & \textbf{\shortstack[r]{Claude\\Sonnet 5.5}} & \textbf{\shortstack[r]{GPT-6 Luna\\(chat)}} & \textbf{\shortstack[r]{MedGemma\\27B}}\\
\midrule
MANTA-Bench medical & 6,700 & \best{86.1} & \best{86.1} & 71.2 (liquid-d1-ultra) & 76.0 & 74.6 & 62.4 & 52.3\\
MANTA-Bench medical, out-of-domain only & 554 & 74.4 & 71.5 & 73.3 (liquid-d1-ultra) & 73.6 & \best{79.1} & 69.9 & 52.3\\
Medical QA (4 benchmarks) & 1,978 & 82.7 & 75.0 & 85.9 (mammoth-1) & \best{90.0} & 87.5 & 83.0 & 71.9\\
Medical knowledge and reasoning & 976 & 59.5 & 51.4 & 73.7 (mammoth-1) & \best{78.8} & 71.9 & 64.8 & 47.9\\
Medical exam sets with images & 1,005 & 63.1 & 54.2 & 70.2 (liquid-d1-ultra) & \best{87.1} & 78.6 & 63.3 & 47.5\\
MANTA-Bench general & 5,792 & \best{90.7} & 90.1 & 86.8 (pplx-decider-v1.2) & 88.5 & 86.0 & 79.6 & 74.0\\
\bottomrule
\end{tabular}

\end{adjustbox}
\end{table}

\begin{figure}[!htb]
\centering
\includegraphics[width=\textwidth]{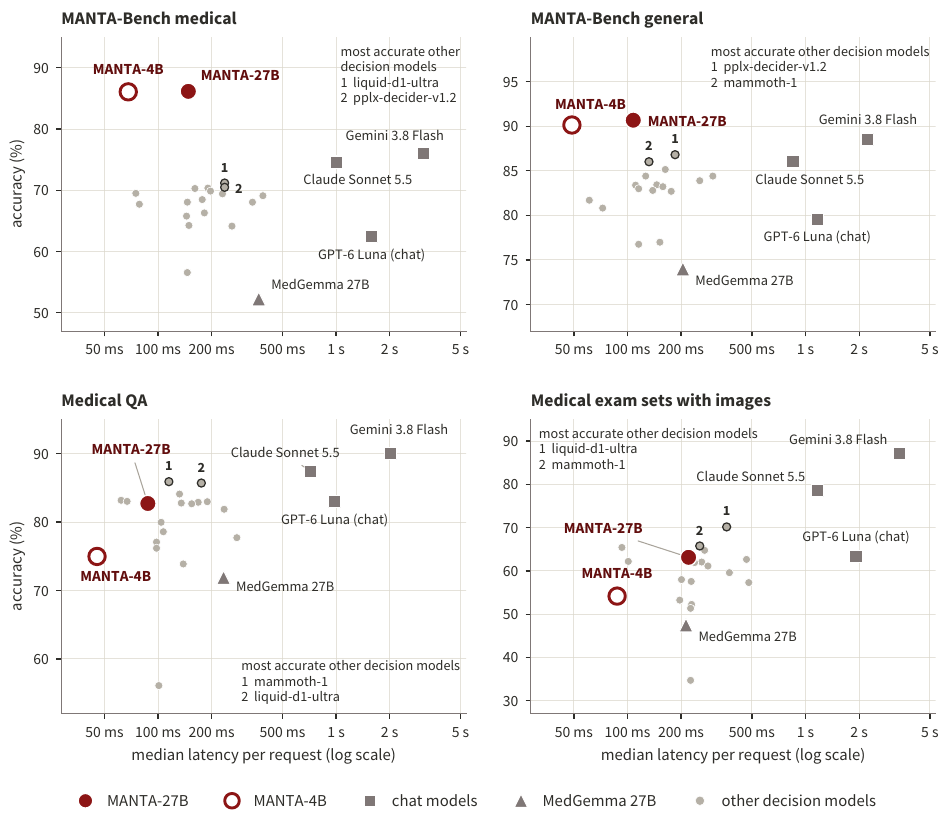}
\caption{\textbf{Accuracy against median latency per request.} Accuracy: four rows of Table~\ref{tab:summary}. Latency: the median over the requests of each panel.}
\label{fig:latency}
\end{figure}

Across the comparison subsets, \manta{} leads on the medical and general rows of \manta-Bench, whereas the chat models lead on the
exam-style question sets (Table~\ref{tab:summary}). At the same time, \manta{} answers at a fraction of the latency of the chat models
(Figure~\ref{fig:latency} and Section~\ref{sec:eval-latency}).

\subsection{\manta-Bench}\label{sec:eval-bench}

\begin{table}[!htb]
\centering\footnotesize\sffamily
\caption{\textbf{\manta-Bench medical, decision models.} 57,163 questions (51,334 in-domain, 5,829 out-of-domain) that all 20 image-capable
models answered; the 8 best models and Clef with open weights. Accuracy in \% with 95\,\% interval. Bold: best of the column among all 20
models.}
\label{tab:bench-medical}
\begin{adjustbox}{max width=\textwidth}
\begin{tabular}{@{}lrrrrrr@{}}
\toprule
\textbf{Model} & \textbf{Accuracy} & \textbf{ECE-15} & \textbf{In-domain acc.} & \textbf{ECE-15} & \textbf{Out-of-domain acc.} & \textbf{ECE-15}\\
\midrule
\rowcolor{cardinal!7}\textbf{MANTA-27B} & \best{86.0} {\scriptsize\color{stone}[85.7, 86.4]} & 0.030 & \best{87.8} & 0.021 & \best{70.6} & 0.109\\
\rowcolor{cardinal!7}\textbf{MANTA-4B} & 85.3 {\scriptsize\color{stone}[85.0, 85.7]} & 0.039 & 87.3 & 0.028 & 68.5 & 0.139\\
liquid-d1-ultra & 71.0 {\scriptsize\color{stone}[70.6, 71.5]} & \best{0.013} & 71.2 & \best{0.013} & 69.3 & 0.035\\
mammoth-1 & 69.9 {\scriptsize\color{stone}[69.5, 70.4]} & 0.051 & 70.2 & 0.049 & 67.2 & 0.075\\
pplx-decider-v1.2 & 69.9 {\scriptsize\color{stone}[69.4, 70.3]} & 0.018 & 70.2 & 0.018 & 67.2 & 0.038\\
liquid-d1.1 & 69.6 {\scriptsize\color{stone}[69.2, 70.1]} & 0.039 & 70.0 & 0.037 & 66.5 & 0.075\\
liquid-d1 & 69.5 {\scriptsize\color{stone}[69.0, 69.9]} & 0.055 & 70.1 & 0.052 & 64.5 & 0.095\\
jev-1.14 & 69.0 {\scriptsize\color{stone}[68.6, 69.5]} & 0.041 & 69.6 & 0.040 & 64.0 & 0.053\\
Clef (open weights) & 68.6 {\scriptsize\color{stone}[68.2, 69.1]} & 0.033 & 68.8 & 0.033 & 66.8 & \best{0.030}\\
\bottomrule
\end{tabular}

\end{adjustbox}
\end{table}

\paragraph{Medical, in-domain.} On the in-domain medical questions, \mantab{} and \mantas{} reach 87.8\,\% and 87.3\,\%, whereas the other
decision models reach 55 to 71\,\% (Table~\ref{tab:bench-medical}). Clef with open weights, which shares the architecture of \manta{} but has
no medical training, reaches 68.8\,\%. \manta{} also leads on the medical text questions alone (8,250 questions, 27 models), where \mantab{}
reaches 87.7\,\%, \mantas{} 85.2\,\% and the best other model 82.0\,\%.

\paragraph{General.} \manta{} likewise leads on the general part (23,231 questions from 37 text and image sources), where \mantab{} reaches
91.3\,\% and \mantas{} 90.4\,\%, compared with 87.2\,\% for the best other model and 85.0\,\% for Clef with open weights.

\subsection{Out-of-domain data sets}\label{sec:eval-ood}

On the 5,829 out-of-domain questions of Table~\ref{tab:bench-medical}, \mantab{} has the highest pooled accuracy (70.6\,\%), 1.4 points ahead
of liquid-d1-ultra (95\,\% interval of the paired difference: 0.2 to 2.6). Its calibration on these data sets, however, is weaker than
in-domain, with an ECE-15 of 0.109 for \mantab{} and 0.139 for \mantas, against 0.035 for liquid-d1-ultra.

\paragraph{Task and acquisition questions.}\label{sec:eval-kinds} These pooled numbers mix the task questions of a data set with its
acquisition questions (Section~\ref{sec:data-conversion}), and the share of acquisition questions differs between data sets. We therefore
separate the two kinds on the full test split in Table~\ref{tab:kinds}, and report all 18 out-of-domain data sets in
Table~\ref{tab:ood-kinds}.

\begin{table}[!htb]
\centering\footnotesize\sffamily
\caption{\textbf{Medical image questions by kind, full test split.} Accuracy in \%, ECE-15 in brackets. Chance: the mean of
1 / (number of options).}\label{tab:kinds}
\begin{tabular}{@{}L{5.6cm}rrrrr@{}}
\toprule
\textbf{Questions} & \textbf{$n$} & \textbf{Chance} & \textbf{\mantab} & \textbf{\mantas} & \textbf{Clef (open weights)}\\
\midrule
In-domain test, task questions & 1,529,783 & 27.0 & 87.9 (0.031) & 87.6 (0.035) & 61.9 (0.052)\\
In-domain test, acquisition questions & 367,580 & 9.9 & 98.0 (0.014) & 97.8 (0.017) & 82.9 (0.036)\\
\midrule
Out-of-domain, task questions & 471,771 & 34.3 & 62.2 (0.118) & 59.5 (0.141) & 59.4 (0.054)\\
Out-of-domain, acquisition questions & 144,996 & 9.4 & 86.7 (0.090) & 87.4 (0.096) & 87.2 (0.072)\\
\bottomrule
\end{tabular}

\end{table}

In-domain, the medical training improves both kinds of questions, and the task questions most (87.9\,\% against 61.9\,\% for Clef).
Out-of-domain, in contrast, the three models perform equally on the acquisition questions (about 87\,\%). On the out-of-domain task
questions, \mantab{} is 2.8 points ahead of Clef, and with equal weight per data set, the means are 46.4\,\% (\mantab), 43.6\,\% (\mantas)
and 41.1\,\% (Clef). On the comparison subset, \mantab{} and liquid-d1-ultra reach almost the same mean over the nine data sets (53.5\,\% and
53.6\,\%), but with large differences per data set in both directions (Table~\ref{tab:ood-tasks}).

\begin{table}[!htb]
\centering\footnotesize\sffamily
\caption{\textbf{Out-of-domain task questions, comparison subset.} Accuracy in \% on the task questions that all 19 decision models
answered (at most 200 requests per data set). Rank: \mantab{} among the 19 models (\mantas{} is not one of them).}\label{tab:ood-tasks}
\begin{tabular}{@{}L{2.9cm}L{5.3cm}rrL{3.2cm}r@{}}
\toprule
\textbf{Data set} & \textbf{Task} & \textbf{$n$} & \textbf{\mantab} & \textbf{Best other model} & \textbf{Rank}\\
\midrule
BBBC054 & morphology of a boxed microglial cell & 200 & 38.5 & pplx-decider-v1.2 49.5 & 8\\
CADICA & coronary lesion present; degree of stenosis & 304 & \best{52.6} & gpt-6-luna 45.4 & 1\\
DSAD & abdominal structure in a region (surgery video) & 351 & \best{41.6} & liquid-d1-ultra 34.8 & 1\\
FETAL\_PLANES\_DB & standard fetal ultrasound plane & 200 & 56.5 & liquid-d1-ultra 80.5 & 14\\
FPUS23 & fetal pose, plane, structure in a box (phantom) & 384 & 46.6 & drex-max 48.4 & 3\\
GastroVision & endoscopic finding or landmark (24 options) & 200 & 42.0 & liquid-d1-ultra 48.5 & 9\\
GRAZPEDWRI-DX & wrist fracture; finding in a box; finding present & 1,297 & \best{82.5} & clef-omni 77.5 & 1\\
MLL23 & blood cell type with maturation stage (18 classes) & 200 & \best{46.5} & liquid-d1-ultra 40.5 & 1\\
OLIVES & OCT biomarkers present; disease & 1,519 & 74.7 & liquid-d1-ultra 80.0 & 14\\
\midrule
Mean over data sets & & & 53.5 & liquid-d1-ultra 53.6 & 2\\
\bottomrule
\end{tabular}
\end{table}

Accuracy is far lower on labels that no training source contains than on known labels of the same data set, with 30\,\% against 64\,\% on
MLL23, 38\,\% against 81\,\% on FPUS23 and 39\,\% against 72\,\% on GastroVision.

\subsection{Medical question sets}\label{sec:eval-qa}

\begin{table}[!htb]
\centering\footnotesize\sffamily
\caption{\textbf{Medical QA.} Accuracy in \% on the questions that all 27 decision models answered (MedQA 1,271, MedMCQA 4,114, PubMedQA 500,
HEAD-QA 2,658). The 7 best models, \mantas{} and Clef with open weights.}\label{tab:qa-classic}
\begin{tabular}{@{}lrrrrrr@{}}
\toprule
\textbf{Model} & \textbf{MedQA} & \textbf{MedMCQA} & \textbf{PubMedQA} & \textbf{HEAD-QA} & \textbf{Mean} & \textbf{ECE-15 (mean)}\\
\midrule
liquid-d1-ultra & \best{91.8} & \best{78.4} & \best{82.2} & \best{91.6} & \best{86.0} & \best{0.026}\\
mammoth-1 & 89.9 & 78.2 & 81.8 & 91.2 & 85.3 & 0.040\\
liquid-d1.1 & 89.9 & 74.9 & 80.8 & 90.1 & 83.9 & 0.039\\
\rowcolor{cardinal!7}\textbf{MANTA-27B} & 88.5 & 75.8 & 80.6 & 89.5 & 83.6 & 0.059\\
drex-max & 89.1 & 76.2 & 79.6 & 88.7 & 83.4 & 0.050\\
jev-1.14 & 89.1 & 75.4 & 78.6 & 90.3 & 83.4 & 0.058\\
pplx-decider-v1.2 & 88.7 & 74.5 & 80.4 & 89.4 & 83.3 & 0.044\\
Clef (open weights) & 84.9 & 70.2 & 75.0 & 86.9 & 79.3 & 0.058\\
\rowcolor{cardinal!7}\textbf{MANTA-4B} & 75.2 & 67.8 & 78.6 & 82.6 & 76.1 & 0.091\\
\bottomrule
\end{tabular}

\end{table}

On the four medical QA benchmarks, whose training splits were part of the training data, \mantab{} reaches a mean of 83.6\,\% (rank 4 of
27; best 86.0\,\%), 4.3 points above Clef with open weights, and \mantas{} reaches 76.1\,\% (Table~\ref{tab:qa-classic}). On the full MedQA
test set (1,273 questions), \mantab{} scores 88.5\,\%. The picture differs on the knowledge and reasoning benchmarks, which were not used in
training. On MMLU-medical, \mantab{} still reaches 88.8\,\% (best 93.3\,\%), but on MedXpertQA-Text, which consists of long vignettes with
ten options, it reaches only 29.9\,\% and \mantas{} 20.3\,\%, against 59.2\,\% for the best decision model. Finally, on the exam sets with
images, \mantab{} has a mean of 62.7\,\% (rank 6 of 20), 2.7 points above Clef with open weights, whereas the best decision model reaches
70.3\,\% and Gemini 3.8 Flash 87.1\,\% on the chat-comparison subset (Table~\ref{tab:summary}). Exam questions that require broad medical
knowledge thus remain the setting in which chat models hold a clear advantage over \manta. The model cards report every model on every
benchmark.

\subsection{Calibration and selective prediction}\label{sec:eval-calibration}

Since \manta{} returns a probability for every option, its answers can be ranked by confidence, so that a system can act on the most
confident answers and defer the others. Table~\ref{tab:selective} shows the accuracy of \mantab{} when only the most confident answers are
kept. In-domain, \mantab{} can answer 70 to 90\,\% of the questions at an accuracy of at least 95\,\%, whereas on the out-of-domain data sets
this coverage drops to 31\,\%.

\begin{table}[!htb]
\centering\footnotesize\sffamily
\caption{\textbf{Selective prediction, \mantab, full test split.} Questions ranked by the top probability; accuracy in \%. Coverage at
95\,\%: the largest share of questions that can be answered at an accuracy of at least 95\,\%.}\label{tab:selective}
\begin{tabular}{@{}L{4.6cm}rrrrr@{}}
\toprule
\textbf{Questions} & \textbf{$n$} & \textbf{Accuracy} & \textbf{at 80\,\% coverage} & \textbf{at 50\,\% coverage} & \textbf{Coverage at 95\,\%}\\
\midrule
In-domain, medical image & 1,897,363 & 89.9 & 97.1 & 99.0 & 88.2\,\%\\
In-domain, medical text & 118,052 & 83.0 & 91.8 & 98.4 & 70.5\,\%\\
In-domain, general image & 210,182 & 90.5 & 97.6 & 99.9 & 89.8\,\%\\
In-domain, general text & 425,265 & 90.2 & 97.6 & 99.8 & 89.1\,\%\\
Out-of-domain, medical image & 616,767 & 67.9 & 77.5 & 88.6 & 31.0\,\%\\
\bottomrule
\end{tabular}
\end{table}

\paragraph{``None of these''.} In a probe, we removed
the correct option from half of the eligible menus and added a ``none of these'' option to all of them. The probability assigned to ``none of
these'' separates the two cases with an AUROC of 1.000 on the development set and 0.960 on the out-of-domain sets.

\subsection{Latency}\label{sec:eval-latency}

\begin{table}[!htb]
\centering\footnotesize\sffamily
\caption{\textbf{Median time per request.} Local models: one H100 (80\,GB), BF16, batch size 1. API models: the server-side time that the
API gateway reports.}\label{tab:latency}
\begin{tabular}{@{}L{5.0cm}rrr@{}}
\toprule
\textbf{Model} & \textbf{\manta-Bench medical} & \textbf{Medical question sets} & \textbf{\manta-Bench general}\\
\midrule
\rowcolor{cardinal!7}\textbf{\mantas} & 68\,ms & 46\,ms & 49\,ms\\
\rowcolor{cardinal!7}\textbf{\mantab} & 148\,ms & 89\,ms & 108\,ms\\
MedGemma 27B (local, vLLM) & 368\,ms & 233\,ms & 205\,ms\\
Claude Sonnet 5.5 (API) & 1,011\,ms & 776\,ms & 850\,ms\\
GPT-6 Luna (API, chat) & 1,582\,ms & 1,124\,ms & 1,164\,ms\\
Gemini 3.8 Flash (API) & 3,080\,ms & 2,389\,ms & 2,240\,ms\\
\bottomrule
\end{tabular}
\end{table}

Since a request costs one forward pass over the prompt and no generated tokens, \manta{} answers in a fraction of the time of the chat
models that we compared (Table~\ref{tab:latency}). The medical requests of the latency sample have a median of 598 prompt tokens, and
70\,\% of them contain an image. With batching, \mantab{} answers 6 to 11 requests per second on one H100.

\clearpage
\section{Integration into agentic frameworks}\label{sec:agentic}

\subsection{Motivation}\label{sec:agentic-why}

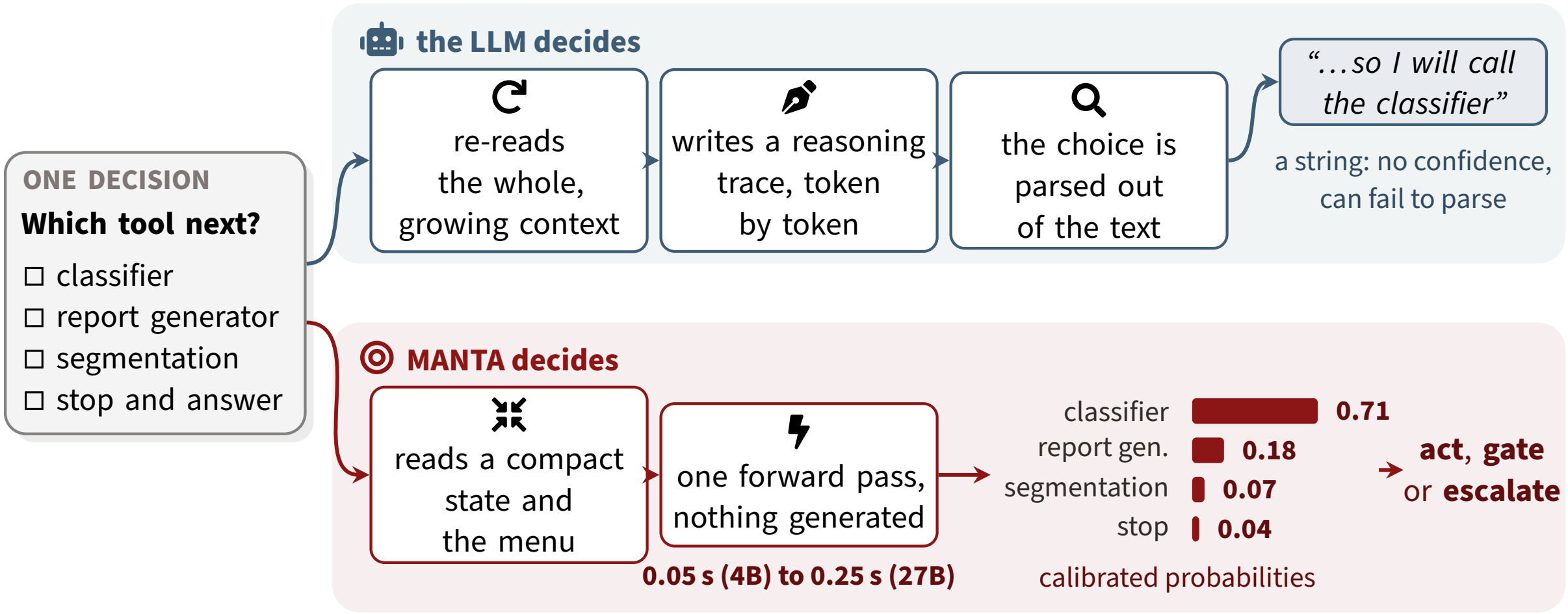
\begin{figure}[!b]
\centering
\begin{tikzpicture}[x=1cm,y=1cm,font=\sffamily\small,
  step/.style={rounded corners=4pt,draw=#1,line width=0.8pt,fill=white,text width=2.6cm,minimum height=1.45cm,align=center,inner sep=3pt,
               font={\sffamily\small\hyphenpenalty=10000\exhyphenpenalty=10000}},
  lane/.style={rounded corners=8pt,fill=#1,draw=none},
  flow/.style={-{Stealth[length=5pt,width=5pt]},line width=1.1pt,#1}]
\fill[lane=slate!7] (3.3,0.3) rectangle (15.85,2.95);
\fill[lane=cardinal!7] (3.3,-3.25) rectangle (15.85,-0.3);
\node[anchor=north west,text=slate,font=\sffamily\small\bfseries] at (3.45,2.9) {\faIcon{robot}\ \ the LLM decides};
\node[anchor=north west,text=cardinal,font=\sffamily\small\bfseries] at (3.45,-0.35) {\faIcon{\iconDecide}\ \ \manta\ decides};
\node[rounded corners=6pt,draw=ink!60,fill=cloud,line width=0.8pt,text width=2.7cm,align=left,inner sep=5pt,drop shadow={opacity=0.15}] (dp) at (1.5,0) {%
  {\footnotesize\bfseries\color{stone} ONE DECISION}\\[1pt]
  {\small\bfseries Which tool next?}\\[3pt]
  \small $\square$ classifier\\ $\square$ report generator\\ $\square$ segmentation\\ $\square$ stop and answer};
\node[step=slate] (l1) at (5.1,1.35) {\faIcon{redo}\\ re-reads the whole, growing context};
\node[step=slate] (l2) at (8.05,1.35) {\faIcon{pen-nib}\\ writes a reasoning trace, token by token};
\node[step=slate] (l3) at (11.0,1.35) {\faIcon{search}\\ the choice is parsed out of the text};
\node[rounded corners=4pt,draw=slate,fill=slate!12,line width=0.8pt,text width=2.5cm,align=center,inner sep=3pt,font=\sffamily\small] (lo) at (14.3,2.15)
  {\itshape ``\dots so I will call the classifier''};
\node[text=slate!80!black,font=\sffamily\footnotesize,align=center,anchor=north] at ([yshift=-0.1cm]lo.south) {a string: no confidence,\\ can fail to parse};
\draw[flow=slate] (dp.east) ++(0,0.3) to[out=0,in=180] (l1.west);
\draw[flow=slate] (l1) -- (l2); \draw[flow=slate] (l2) -- (l3); \draw[flow=slate] (l3.east) to[out=0,in=180] (lo.west);
\node[step=cardinal] (m1) at (5.1,-1.85) {\faIcon{compress-arrows-alt}\\ reads a compact state and the menu};
\node[step=cardinal] (m2) at (8.05,-1.85) {\faIcon{bolt}\\ one forward pass, nothing generated};
\node[font=\sffamily\footnotesize\bfseries,text=cardinaldark,anchor=north] at (8.05,-2.62) {0.05\,s (4B) to 0.25\,s (27B)};
\draw[flow=cardinal] (dp.east) ++(0,-0.3) to[out=0,in=180] (m1.west);
\draw[flow=cardinal] (m1) -- (m2); \draw[flow=cardinal] (m2.east) -- (10.0,-1.85);
\foreach \lab/\p/\y in {classifier/0.71/-1.2, report gen./0.18/-1.6, segmentation/0.07/-2.0, stop/0.04/-2.4} {
  \node[anchor=east,font=\sffamily\footnotesize,text=ink] at (11.95,\y) {\lab};
  \fill[cardinal,rounded corners=1.2pt] (12.05,\y-0.13) rectangle ++(\p*1.8,0.26);
  \node[anchor=west,font=\sffamily\footnotesize\bfseries,text=cardinaldark] at (12.1+\p*1.8,\y) {\p};}
\node[anchor=north,font=\sffamily\footnotesize,text=cardinaldark] at (11.9,-2.65) {calibrated probabilities};
\node[font=\sffamily\small,text=cardinaldark,align=center,text width=1.75cm] at (15.0,-1.8) {\textbf{act}, \textbf{gate} or \textbf{escalate}};
\draw[flow=cardinal] (13.95,-1.8) -- (14.2,-1.8);
\end{tikzpicture}
\caption{\textbf{One decision, made by an LLM or by \manta.} Top: within an agent, the LLM makes a choice by re-reading its context, generating a
reasoning trace and having the choice parsed from its output. Bottom: \manta\ reads a compact state and the set of options, and returns a probability
for each option in a single forward pass (probabilities shown for illustration). The framework can act on the most likely option, apply a threshold
to its probability, or defer to the LLM when \manta\ is uncertain.}
\label{fig:agentic-why}
\end{figure}

LLM-based agents are increasingly proposed for clinical tasks, from answering questions about chest radiographs~\citep{fallahpour2025medrax} and
therapeutic questions~\citep{gao2025txagent} to simulated consultations~\citep{schmidgall2024agentclinic} and multi-stage clinical
workflows~\citep{liu2024medchain}. In these systems, a language model is called many times per case: to select a tool, to judge whether the collected
evidence suffices, to route the case to another agent, to accept or reject a draft, to turn a tool's output into a finding, and finally to answer.
This mirrors the clinical work-up of a patient, which consists largely of choices from a short list of options (which test to order, which specialist
to consult, whether the evidence is sufficient, which diagnosis fits), with only the final note written as free text. Similarly, most LLM calls in an
agent are \emph{choices over a small, known set of options}. However, the agent makes each of these choices by generating text
(Figure~\ref{fig:agentic-why}, top): the LLM re-reads its full, growing context, writes a reasoning trace token by token, and the choice is then
parsed from its output, without any measure of the model's confidence.

Decision models~\citep{clef2026,typesafe_jev,openai_decisions}, and \manta\ in particular, are designed for exactly this type of question
(Figure~\ref{fig:agentic-why}, bottom). \manta\ reads a state (e.g., a short text, a JSON record or one or more images) together with the set of
options, and returns calibrated probabilities over these options in a single forward pass, without generating
text. We therefore hypothesized that delegating these choices from the LLM to
\manta\ benefits an agentic system in three ways:
\begin{itemize}[leftmargin=1.6em,itemsep=2pt]
\item[\textcolor{cardinal}{\faIcon{\iconDecide}}] \textbf{Better decisions.} \manta\ is trained on medical decisions of this form and its
      probabilities are calibrated, whereas the LLM's choice is a by-product of text generated for another purpose, and the confidence of medical
      language models is often poorly calibrated~\citep{byun2026overconfidence}.
\item[\textcolor{cardinal}{\faIcon{coins}}] \textbf{Less LLM work.} No tokens are generated, and the state can be a compact summary of the context.
      A decision by \mantab\ on a 600-token state costs about as much as one call of a 4B LLM with a 3,000-token prompt and 150 generated tokens, and a
      decision by \mantas\ about a seventh of that.
\item[\textcolor{cardinal}{\faIcon{sliders-h}}] \textbf{Control.} The probability can be thresholded, so that the agent acts when \manta\ is
      confident, defers to the LLM or to a clinician when it is not, and stops as soon as the evidence is sufficient.
\end{itemize}
In this setup, \manta\ makes the decisions and the LLM generates the text. Here, we test this division of labour in ten agentic systems that other groups built
around an LLM, and ask at which decision points \manta\ can take over from the LLM, and how this affects accuracy and compute.

\subsection{Decision points}\label{sec:agentic-patterns}

\begin{figure}[t]
\centering
\begin{tikzpicture}[x=1cm,y=1cm,font=\sffamily,
  pat/.style={circle,fill=cardinal,text=white,minimum size=0.58cm,inner sep=0pt,font=\footnotesize},
  stage/.style={rounded corners=4pt,fill=cloud,draw=stone!60,line width=0.5pt,font=\sffamily\scriptsize,text=ink,align=center,inner sep=3pt},
  lab/.style={text width=4.0cm,inner sep=0pt,font={\sffamily\footnotesize\hyphenpenalty=10000\exhyphenpenalty=10000}},
  spoke/.style={cardinal!45,line width=0.9pt,dash pattern=on 3pt off 2pt}]
\newcommand{\dlabel}[3]{{\normalsize\bfseries\color{cardinaldark}#1}\\[1pt] #2\\[1pt] {\scriptsize\color{palo}#3}}
\def\X{3.4}\def\T{2.75}\def\Y{1.9}
\node[rounded corners=9pt,draw=cardinal,line width=1.3pt,fill=white,align=center,inner xsep=8pt,inner ysep=5pt,font=\sffamily\scriptsize,text=ink]
  (hub) at (0,0) {{\Large\bfseries\color{cardinal}\manta}\\[2pt] one forward pass, no text generated\\ calibrated $P$ over a menu};
\node[pat] (route)  at (0,1.32)   {\faIcon{\iconRoute}};
\node[pat] (rank)   at (\X,\Y)    {\faIcon{\iconRank}};
\node[pat] (read)   at (\X,0)     {\faIcon{\iconRead}};
\node[pat] (check)  at (-\X,0)    {\faIcon{\iconCheck}};
\node[pat] (decide) at (-\X,\Y)   {\faIcon{\iconDecide}};
\draw[spoke] (hub.north) -- (route);
\draw[spoke] (hub.east) -- (read.west);
\draw[spoke] (hub.west) -- (check.east);
\draw[spoke,rounded corners=5pt] (hub.east) -- (\T,0) -- (\T,\Y) -- (rank.west);
\draw[spoke,rounded corners=5pt] (hub.west) -- (-\T,0) -- (-\T,\Y) -- (decide.east);
\node[lab,text width=4.9cm,anchor=south,align=center] at ($(route.north)+(0,0.08)$) {\dlabel{Route}{Which tool or action next? Stop now?}{MedRAX $-$43\,\% cost at $+$0.32}};
\node[lab,anchor=west,align=left]  at ($(rank.east)+(0.2,0.2)$)   {\dlabel{Rank}{Which retrieved candidates are worth keeping?}{TxAgent keeps 2.7 of 10 tools, $-$25\,\% tokens}};
\node[lab,anchor=west,align=left]  at ($(read.east)+(0.2,0)$)   {\dlabel{Read}{What does this image or tool output show?}{MedRAX typed findings $+$0.15}};
\node[lab,anchor=east,align=right] at ($(check.west)+(-0.2,0)$) {\dlabel{Check}{Is this draft or step good enough to accept?}{MedChain critic gate $-$39\,\% calls, $+$0.03}};
\node[lab,anchor=east,align=right] at ($(decide.west)+(-0.2,0.2)$){\dlabel{Decide}{Which answer, label or verdict?}{MedRAX $+$0.30, Meissa panel $+$0.29}};
\node[stage,anchor=north] at (0,-1.02) {\faIcon{tools}\ \textbf{stays with the framework:} running the tools\ \ \textperiodcentered\ \ writing the text (tool arguments, reports, answers)};
\end{tikzpicture}
\caption{\textbf{The five types of decision at which \manta\ replaces the LLM.} Each is a category of use: a choice over a set of options that
occurs, in some form, in the agents studied here. Red: the decision types. Green: the largest effect measured for each type (\mantab, change
relative to the unmodified framework; Section~\ref{sec:agentic-results}). Grey: what always stays with the framework.}
\label{fig:agentic-overview}
\end{figure}
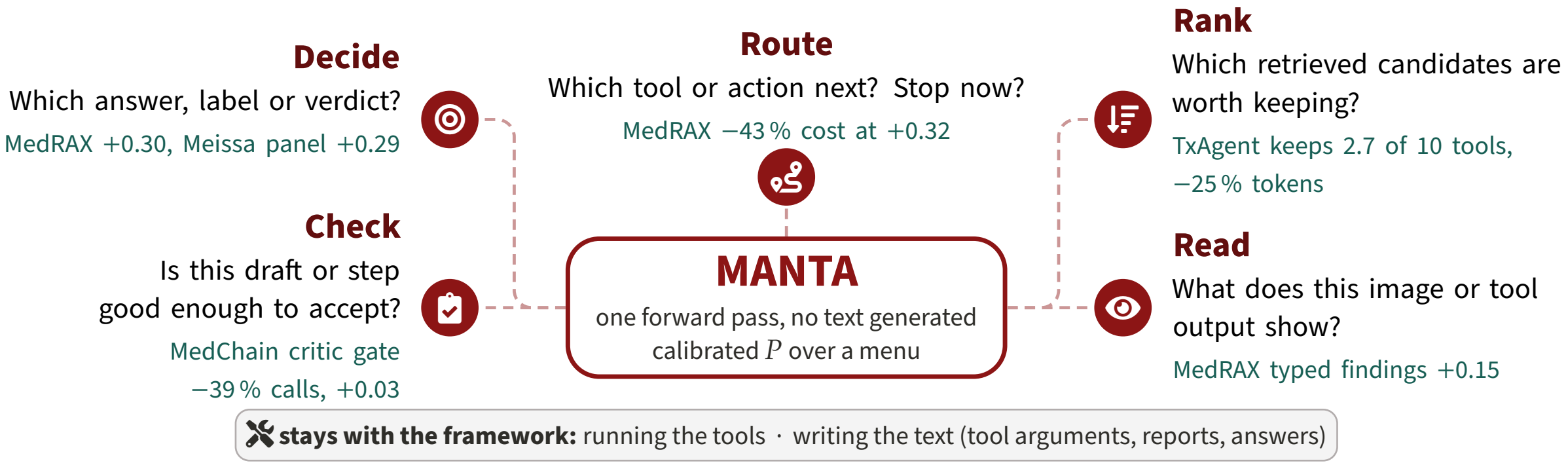

Across the ten frameworks studied here, every choice that the LLM makes over a set of options falls into one of five types
(Figure~\ref{fig:agentic-overview}). \patname{Route}: which tool or action to take next, or whether to stop. \patname{Rank}: which of several retrieved
candidates (tools, cases or answers) to keep. \patname{Read}: what an image or a raw tool output shows, as typed findings. \patname{Check}: whether a
draft, a step or a segmentation mask is good enough to accept, or whether a critic should intervene. \patname{Decide}: which answer, label or
verdict to give, or which stage to move to next. These five types are categories of use: frameworks differ in which of them they contain and how
often each occurs (Section~\ref{sec:agentic-frameworks} and the case studies of Section~\ref{sec:agentic-cases}), and \manta\ can take over any of
them, alone or in combination, without further changes to the framework. Two steps remain with the framework by design: running the tools, and
generating text that is read by a tool or a clinician.

\subsection{Frameworks and protocol}\label{sec:agentic-frameworks}

We selected ten published frameworks that cover the main types of clinical agents: tool-using agents (MedRAX~\citep{fallahpour2025medrax},
Meissa~\citep{chen2026meissa}, TxAgent~\citep{gao2025txagent}), multi-agent clinical workflows (MedChain~\citep{liu2024medchain},
ClinicalAgents~\citep{ge2026clinicalagents}, AgentClinic~\citep{schmidgall2024agentclinic}, MARC~\citep{shetty2026marc},
ClinSeekAgent~\citep{wu2026clinseekagent}), an imaging diagnosis pipeline (MedAgent-Pro~\citep{wang2025medagentpro}) and a research
pipeline (SPARK~\citep{spark2026}). Although these frameworks differ in design, they share a
common anatomy when their decisions are sorted into the five types of Figure~\ref{fig:agentic-overview}. Most make choices over a set of options
of three of the five types, and the same plug-ins recur across frameworks, including a stop gate in five frameworks and a final-answer choice in seven
(Table~\ref{tab:agentic-best}, Section~\ref{sec:agentic-cases} and Appendix~\ref{app:agentic-frameworks}). For each framework, we listed every decision that its LLM makes at inference time, and implemented \manta\ at those decisions that have a
defined set of options. We then ran each resulting configuration on the framework's own benchmark and compared it with the unmodified framework
(\emph{base}).

\begin{protocolbox}[Evaluation protocol]
\small
\begin{itemize}[leftmargin=1.2em,itemsep=1pt]
\item \textbf{Metering.} All LLM calls of every framework, local or remote, were routed through a single logging proxy that records the number of
      calls, tokens, latency and the provider's cost per call. For frameworks that run only local models, we additionally report analytic FLOPs,
      including those of \manta.
\item \textbf{Backbones.} We used the backbone of each original paper: closed models through their APIs (GPT-4o, Gemini 2.5 Flash; gpt-5-mini in place
      of o3-mini) and open models served locally. Licence-restricted data (MIMIC-IV) were processed locally and did not leave the cluster.
\item \textbf{Model sizes.} Every plug-in was evaluated with \mantab\ and, without changes, with \mantas, both used as released (request format and
      calibration as in Sections~2 to~5) and without fine-tuning on the traces of any framework. Thresholds were fixed in advance (0.5 for yes/no
      decisions, 0.7 to 0.9 for answering without the LLM) or tuned on training-split items only.
\item \textbf{Data leakage.} Items included in \manta's training data were removed before evaluation (58 of 200 PubMedQA items, 94 of 200 OSCE
      scenarios, and all MedQA-derived AgentClinic scenarios). Each framework was evaluated on 100 to 400 items (Appendix~\ref{app:agentic-runs}).
\end{itemize}
\end{protocolbox}

\subsection{Results}\label{sec:agentic-results}

\begin{keyfindings}[Summary]
\begin{itemize}[itemsep=2pt]
\item \textbf{Overall.} In nine of the ten frameworks, at least one plug-in improved the end task or reproduced the LLM's
      decisions at a fraction of the cost, and in eight of these, the same plug-in also reduced the LLM work. ClinSeekAgent is the exception
      (Appendix~\ref{app:agentic-clinseek}).
\item \textbf{\pDecide\ Final decisions.} When \manta\ selects the final answer among the options that the
      framework already lists, accuracy increases by 4 to 37 points. These decisions account for most of the accuracy gain.
\item \textbf{\pRoute\,\pCheck\ Routing and checking.} When \manta\ decides when to stop, which tool to call next and
      whether to accept a step, while the LLM continues to generate the text, the LLM work decreases by 43 to 82\,\% at equal or higher accuracy. These decisions account for most of the savings.
\item \textbf{Classification tasks.} \manta\ alone outperforms the full agent, suggesting that for these tasks the agentic scaffolding adds cost but not accuracy.
\item \textbf{Model size.} \mantas\ suffices for control decisions: it retains every saving and 50 to 100\,\% of the accuracy gain, whereas \mantab\ is preferable
      when \manta\ must answer a knowledge-intensive text question itself.
\end{itemize}
\end{keyfindings}

\begin{figure}[p]
\centering
\includegraphics[width=\textwidth]{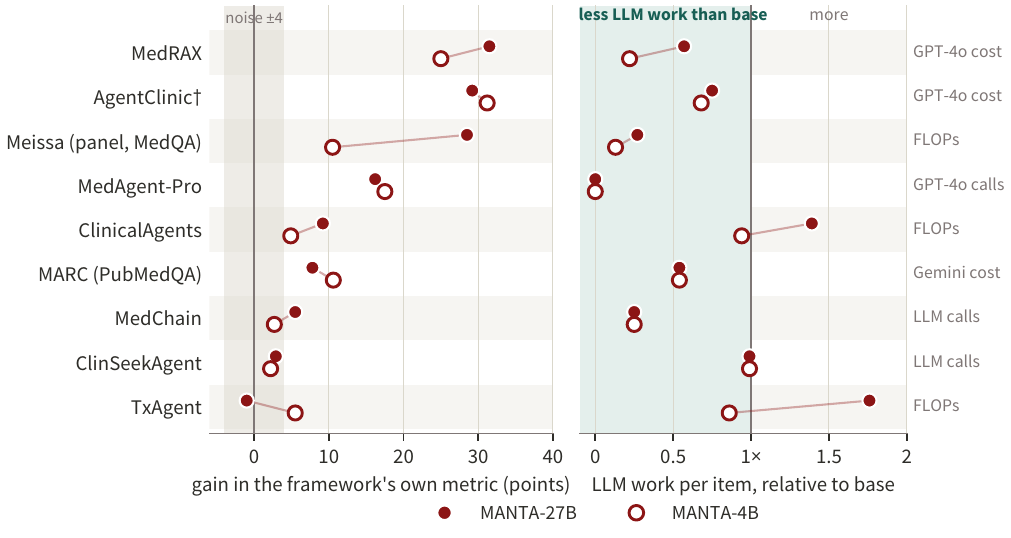}
\caption{\textbf{Best \manta\ configuration per framework.} Left: gain in the framework's own metric relative to the unmodified framework, in points.
Right: LLM work per item relative to the unmodified framework, in the unit in which the framework is billed (right margin). Filled markers: \mantab;
open markers: \mantas. $^\dagger$Evaluated on 96 of 120 scenarios. SPARK, which was evaluated as a decision replay, is reported in
Table~\ref{tab:agentic-best}.}
\label{fig:agentic-summary}
\vspace{16pt}
{\footnotesize\sffamily\setlength{\tabcolsep}{3.6pt}
\captionof{table}{\textbf{Best \manta\ configuration per framework.} Base: the unmodified framework on the same leakage-clean items. Metric: accuracy, except
balanced accuracy (MedAgent-Pro), the average stage score (MedChain, ClinicalAgents), F1 (ClinSeekAgent) and the Spearman
correlation with the reasoning-model reviewer (SPARK). LLM work is relative to base, in the framework's own billing unit, and includes \manta's FLOPs
for local frameworks. Icons: the decision points at which \manta\ was plugged in. Last column: where the framework is described in detail.}
\label{tab:agentic-best}
\begin{adjustbox}{max width=\textwidth}\begin{tabular}{@{}l l l cccc l@{}}
\toprule
framework & benchmark (items) & best configuration & base & \mantab & \mantas & LLM work 27B / 4B & details \\
\midrule
MedRAX         & ChestAgentBench (200)  & \pRoute\ tool routing and stop                    & 0.435 & \best{0.750} & 0.685 & 0.57 / 0.22 cost & \S\,\ref{sec:agentic-medrax} \\
AgentClinic    & NEJM image cases (120) & \pRoute\,\pDecide\ stop gate, diagnosis choice    & 0.158 & 0.450 & 0.479$^\dagger$ & 0.75 / 0.68 cost & App.\,\ref{app:agentic-agentclinic} \\
Meissa         & MedQA (200)            & \pDecide\ answer first, panel if unsure           & 0.585 & \best{0.870} & 0.690 & 0.27 / 0.13 FLOPs & \S\,\ref{sec:agentic-meissa} \\
MedAgent-Pro   & REFUGE (200 eyes)      & \pRead\,\pCheck\,\pDecide\ every GPT-4o step      & 0.581 & 0.744 & \best{0.756} & 0 / 0 calls & App.\,\ref{app:agentic-medagentpro} \\
ClinicalAgents & MedChain (200)         & \pRoute\,\pCheck\,\pDecide\ all three plug-ins    & 0.418 & \best{0.510} & 0.467 & 1.39 / 0.94 FLOPs & App.\,\ref{app:agentic-clinicalagents} \\
MARC           & PubMedQA (142)         & \pDecide\ verdict with LLM fallback               & 0.704 & 0.782 & \best{0.810} & 0.54 / 0.54 cost & App.\,\ref{app:agentic-marc} \\
MedChain       & MedChain (200)         & \pRank\,\pCheck\,\pDecide\ all plug-ins           & 0.535 & \best{0.590} & 0.562 & 0.25 / 0.25 calls & \S\,\ref{sec:agentic-medchain} \\
ClinSeekAgent  & AgentEHR (150)         & \pRoute\ stop gate                                & 0.319 & 0.348 & 0.341 & 0.99 / 0.99 calls & App.\,\ref{app:agentic-clinseek} \\
TxAgent        & therapy MCQs (200)     & \pRoute\,\pRank\ stop gate, tool re-ranking       & 0.670 & 0.660 & \best{0.725} & 1.76 / 0.86 FLOPs & App.\,\ref{app:agentic-txagent} \\
SPARK          & idea pairs (3,000)     & \pCheck\ duplicate scoring (replay)               & 0.72$^\ddagger$ & \best{0.89} & 0.83 & no API calls & App.\,\ref{app:agentic-spark} \\
\bottomrule
\end{tabular}\end{adjustbox}
\par\smallskip\raggedright\scriptsize $^\dagger$AgentClinic with \mantas: 96 of 120 scenarios (base on these scenarios: 0.167). $^\ddagger$The embedding baseline used by the SPARK authors.
}
\end{figure}

Figure~\ref{fig:agentic-summary} and Table~\ref{tab:agentic-best} summarize, for each framework, the configuration of plug-ins with the largest
benefit. Points in the green region of the right panel require less LLM work than the unmodified framework, and points further to the right in the
left panel correspond to larger gains. Three frameworks are described in detail in Section~\ref{sec:agentic-cases}; the other seven, with their
workflows, every configuration and both model sizes, in Appendix~\ref{app:agentic-frameworks}, one subsection per framework (last column of
Table~\ref{tab:agentic-best}).

\subsection{Case studies}\label{sec:agentic-cases}

To illustrate these findings, we describe three frameworks in more detail, each representing one way in which \manta\ improves an agent: selecting
the answer and routing the tools in a tool-using agent (MedRAX), replacing the expert groups and the critic in a multi-agent workflow (MedChain), and
answering first with the agent as a fallback (Meissa). For each framework, we show the published workflow, mark the decisions that \manta\ takes over with the icons of
Figure~\ref{fig:agentic-overview}, and report the effect of each plug-in. The other seven frameworks (TxAgent, ClinicalAgents, AgentClinic,
MARC, MedAgent-Pro, ClinSeekAgent and SPARK) are described in the same format, with their workflows, every configuration and both model sizes,
in Appendix~\ref{app:agentic-frameworks}, one subsection each (Appendices~\ref{app:agentic-txagent} to~\ref{app:agentic-spark}).

\subsubsection{MedRAX}\label{sec:agentic-medrax}

MedRAX~\citep{fallahpour2025medrax} answers questions about chest radiographs by letting GPT-4o orchestrate six image tools (an 18-label classifier,
a segmentation model, a report generator, CheXagent, MAIRA-2 grounding and LLaVA-Med). GPT-4o calls the tools, reads their raw outputs and finally
reduces its reasoning to one of six answer letters, without any calibrated component in the pipeline. On a seeded random subset of 200 of the 2,500
ChestAgentBench questions, our GPT-4o baseline reaches an accuracy of 0.435, below the 0.63 reported on the full set with an earlier version of
GPT-4o.

\begin{figure}[H]
\centering
\begin{tikzpicture}[x=1cm,y=1cm]
\node[wfin,text width=2.0cm]   (q) at (1.1,0)   {\wft{wfdata}{Question + CXR}\\ 1--3 images,\\ six options};
\node[wfllm,text width=2.5cm]  (o) at (4.35,0)  {\wft{slate}{GPT-4o orchestrator}\\ calls a tool or stops, and writes the tool arguments};
\node[wftool,text width=3.2cm] (t) at (8.55,0)  {\wft{wftool}{Six CXR tools}\\ classifier, segmentation, report generator, CheXagent, MAIRA-2, LLaVA-Med};
\node[wfllm,text width=2.2cm]  (a) at (12.4,0)  {\wft{slate}{GPT-4o answer turn}\\ reduces its reasoning to one letter};
\node[wfout,text width=1.15cm] (y) at (15.05,0) {\wft{wfout}{Answer}\\ A--F};
\draw[wfarrow] (q) -- (o);
\draw[wfarrow] ([yshift=0.25cm]o.east) -- node[wflab,above]{tool call} ([yshift=0.25cm]t.west);
\draw[wfback]  ([yshift=-0.25cm]t.west) -- ([yshift=-0.25cm]o.east) coordinate[pos=0.5] (ret);
\draw[wfarrow] (o.north) -- ++(0,0.42) -| node[wflab,pos=0.25,above]{no tool call: stop} (a.north);
\draw[wfarrow] (a) -- (y);
\node[wfcall=3.1cm,anchor=north] (c1) at (3.0,-1.25)  {\textbf{Tool routing.} \manta\ chooses the next tool, its image and when to stop; GPT-4o only writes prompts};
\node[wfcall=3.1cm,anchor=north] (c2) at (6.7,-1.25)  {\textbf{Typed findings.} \manta\ turns each raw tool output into present / absent findings};
\node[wfcall=3.1cm,anchor=north] (c3) at (13.1,-1.25) {\textbf{Answer choice.} \manta\ chooses among the six option texts, from the findings and the images};
\draw[wfleader] (o.south west) -- (o.south west |- c1.north);
\draw[wfleader] (ret) -- (ret |- c2.north);
\draw[wfleader] (a.south east) -- (a.south east |- c3.north);
\wfplug{(o.south west)}{\iconRoute}
\wfplug{(ret)}{\iconRead}
\wfplug{(a.south east)}{\iconDecide}
\end{tikzpicture}
\par\vspace{10pt}
{\footnotesize\sffamily
\begin{tabular}{@{}l cc cc@{}}
\toprule
 & \multicolumn{2}{c}{accuracy} & \multicolumn{2}{c}{GPT-4o cost} \\ \cmidrule(lr){2-3}\cmidrule(lr){4-5}
configuration & \mantab & \mantas & \mantab & \mantas \\
\midrule
base: GPT-4o and six tools & 0.435 & 0.435 & 1.00 & 1.00 \\
\pDecide\ answer choice & 0.730 & 0.630 & 0.88 & 1.01 \\
\pRead\ typed tool findings & 0.580 & 0.545 & 0.84 & 0.80 \\
\pRoute\ tool routing and stop & 0.750 & 0.685 & \up{0.57} & \up{0.22} \\
\pRoute\,\pRead\,\pDecide\ all three & 0.715 & 0.660 & \up{0.36} & \up{0.10} \\
\midrule
\manta\ alone, from the images, no agent & \best{0.805} & \best{0.760} & 0 & 0 \\
\manta\ after the four image tools, no LLM & 0.775 & 0.665 & 0 & 0 \\
\bottomrule
\end{tabular}}
\caption{\textbf{MedRAX.} GPT-4o answers multiple-choice questions about chest radiographs by calling six image tools in a loop and finally
reducing its reasoning to one of six answer letters. Red: the decisions that \manta\ takes over, and what \manta\ does at each. Table: accuracy on 200
ChestAgentBench questions and GPT-4o cost per question relative to the unmodified framework (\$0.014).}
\label{fig:agentic-medrax}
\end{figure}

When \manta\ selects the answer from the same evidence, accuracy increases by 30 points. When \manta\ additionally routes the tools, this gain is
retained at 57\,\% of the GPT-4o cost, and at 22\,\% with \mantas, which stops earlier (1.1 tool calls per question against 2.3). However, \manta\
alone, reading only the images, is the most accurate configuration, indicating that on this benchmark the agent adds cost rather than accuracy.

\subsubsection{MedChain}\label{sec:agentic-medchain}

MedChain~\citep{liu2024medchain} processes a case report in five dependent stages: referral to a department, selection of examinations, the imaging
report, the diagnosis and the treatment. At each stage, three ``expert'' LLM calls and a ``manager'' call produce the output after retrieving similar
cases, and a critic LLM accepts or rejects this output up to four times. In our runs, this amounts to 57 backbone calls per case (local
Qwen2.5-VL-7B, 200 test cases, scored by the average of the five stage scores as in the original paper). Three of the five stages end in a choice from
a fixed set of options.

\begin{figure}[H]
\centering
\begin{tikzpicture}[x=1cm,y=1cm]
\node[wfin,text width=1.6cm,minimum height=1.15cm] (c) at (0.95,0) {\wft{wfdata}{Case report}\\ text + images};
\foreach \k/\x/\ti/\su in {1/3.0/T1 Referral/two-level department, 2/5.3/T2 Exams/{9 physical + 10 auxiliary},
                           3/7.6/T3 Imaging/report written by the VLM, 4/9.9/T4 Diagnosis/free text, 5/12.2/T5 Treatment/11 items}
  \node[wfllm,text width=1.75cm,minimum height=1.15cm] (s\k) at (\x,0) {\wft{slate}{\ti}\\ \su};
\node[wfout,text width=1.3cm,minimum height=1.15cm] (y) at (14.75,0) {\wft{wfout}{Score}\\ mean of T1--T5};
\draw[wfarrow] (c) -- (s1); \draw[wfarrow] (s1) -- (s2); \draw[wfarrow] (s2) -- (s3); \draw[wfarrow] (s3) -- (s4); \draw[wfarrow] (s4) -- (s5); \draw[wfarrow] (s5) -- (y);
\node[wfctrl,minimum width=10.75cm] (cr) at (7.78,-1.45) {\wft{stone}{Critic LLM}\ \ accepts or rejects each stage output, up to four rounds};
\foreach \k in {1,2,4,5} {
  \draw[wfarrow] ([xshift=-0.2cm]s\k.south) -- ([xshift=-0.2cm]s\k.south |- cr.north);
  \draw[wfback]  ([xshift=0.2cm]s\k.south |- cr.north) -- ([xshift=0.2cm]s\k.south);}
\node[wftool,text width=1.6cm] (r) at (0.95,-1.55) {\wft{wftool}{Retrieval}\\ 3 similar cases};
\draw[wfback] (r.north) -- (c.south);
\node[wfcall=10.2cm,anchor=south] (cd) at (8.6,1.15) {\textbf{Typed stage outputs.} \manta\ chooses the referral, the examinations and the treatment (yes / no per item) instead of the expert groups};
\coordinate (pk) at ([xshift=-0.4cm]cr.south east);
\node[wfcall=4.4cm,anchor=north] (ck) at (12.55,-2.35) {\textbf{Critic gate.} \manta\ accepts an output when $P(\text{correct})\ge 0.8$; the critic LLM writes only below};
\node[wfcall=2.3cm,anchor=north] (cr2) at (1.15,-2.35) {\textbf{Case re-ranking.} keeps the 3 most relevant of 10};
\foreach \k in {1,2,5} \draw[wfleader] (s\k.north east) -- (s\k.north east |- cd.south);
\draw[wfleader] (pk) -- (pk |- ck.north);
\draw[wfleader] (r.south east) -- (r.south east |- cr2.north);
\wfplug{(r.south east)}{\iconRank}
\wfplug{(pk)}{\iconCheck}
\wfplug{(s1.north east)}{\iconDecide}\wfplug{(s2.north east)}{\iconDecide}\wfplug{(s5.north east)}{\iconDecide}
\end{tikzpicture}
\par\vspace{10pt}
{\footnotesize\sffamily
\begin{tabular}{@{}l cc c@{}}
\toprule
configuration & \mantab & \mantas & LLM calls \\
\midrule
base: MedChain agent & 0.535 & 0.535 & 1.00 \\
\pDecide\ referral choice & 0.548 & 0.539 & 0.92 \\
\pDecide\ exam and treatment selection & 0.563 & 0.545 & 0.68 \\
\pCheck\ critic gate & 0.565 & 0.558 & 0.61 \\
\pDecide\,\pCheck\ referral, exams and treatment, critic gate & 0.584 & 0.554 & \up{0.25} \\
\pRank\,\pCheck\,\pDecide\ all plug-ins (adds case re-ranking) & \best{0.590} & \best{0.562} & \up{0.25} \\
\bottomrule
\end{tabular}}
\caption{\textbf{MedChain.} An LLM workflow that takes a case report through five dependent clinical stages, from referral to treatment; at
each stage, three expert calls and a manager call produce the output, and a critic LLM accepts or rejects it. Red: the decisions that \manta\ takes
over; the imaging report and the free-text diagnosis remain with the LLM. Table: average of the five stage scores on 200 cases and backbone calls per
case relative to the unmodified framework (57.4).}
\label{fig:agentic-medchain}
\end{figure}

For every stage with a fixed set of options, \manta's decision scores higher than the output of the expert group, and the critic gate alone removes
39\,\% of the calls while improving the score. Since the plug-ins act on different stages, their gains are additive, reaching $+$5.5 points at a
quarter of the calls, compared with a run-to-run variation of about two points. \mantas\ retains the full saving and about half of the gain. The critic
gate is an exception, performing almost as well with \mantas\ as with \mantab, likely because a gate only asks whether an output is plausible, which
the smaller model answers as reliably as the larger one.

\subsubsection{Meissa}\label{sec:agentic-meissa}

Meissa~\citep{chen2026meissa} is a 4B model distilled to run published agent designs offline. We evaluated three of these designs: a multi-agent
panel in the style of MDAgents, in which a router rates the difficulty of the question, three recruited experts write opinions and debate, and a
moderator casts the final vote; a simulated consultation in the style of AgentClinic, in which a doctor interviews a patient, orders tests and
declares a diagnosis within 20 turns; and a chest X-ray tool agent in the style of MedRAX, in which the model calls any of eight image tools and
answers when it stops calling them.

\begin{figure}[H]
\centering
\begin{tikzpicture}[x=1cm,y=1cm]
\fill[wflane] (0,0.25) rectangle (15.95,2.0);
\fill[wflane] (0,-2.2) rectangle (15.95,0.05);
\fill[wflane] (0,-5.35) rectangle (15.95,-3.4);
\node[anchor=north west,font=\sffamily\scriptsize,text=stone,align=left] at (0.1,1.95) {\textbf{Panel}\\ MedQA,\\ PubMedQA};
\node[anchor=north west,font=\sffamily\scriptsize,text=stone,align=left] at (0.1,0.0) {\textbf{Consultation}\\ OSCE};
\node[anchor=north west,font=\sffamily\scriptsize,text=stone,align=left] at (0.1,-3.45) {\textbf{CXR tool agent}\\ ChestAgent-\\ Bench};
\node[wfin,text width=1.6cm]   (q)  at (2.6,1.1)   {\wft{wfdata}{Question}\\ MCQ or\\ yes/no/maybe};
\node[wfllm,text width=2.45cm] (ro) at (5.05,1.1)  {\wft{slate}{Difficulty router}\\ easy: one answer; otherwise the panel};
\node[wfllm,text width=3.1cm]  (ex) at (8.55,1.1)  {\wft{slate}{Three experts}\\ write opinions, choose whom to address, debate for two rounds};
\node[wfllm,text width=1.8cm]  (mo) at (12.15,1.1) {\wft{slate}{Moderator}\\ majority vote};
\node[wfout,text width=1.15cm] (a)  at (14.85,1.1) {\wft{wfout}{Answer}};
\draw[wfarrow] (q) -- (ro); \draw[wfarrow] (ro) -- (ex); \draw[wfarrow] (ex) -- (mo); \draw[wfarrow] (mo) -- (a);
\node[wfllm,text width=2.2cm]  (dr) at (3.3,-0.95)  {\wft{slate}{Doctor LLM}\\ asks questions, orders tests, decides when to diagnose};
\node[wfllm,text width=2.2cm,minimum height=0.62cm] (pa) at (7.05,-0.45) {\wft{slate}{Patient LLM}};
\node[wfllm,text width=2.2cm,minimum height=0.62cm] (me) at (7.05,-1.4)  {\wft{slate}{Measurement LLM}};
\node[wfout,text width=2.3cm]  (dx) at (10.6,-0.95) {\wft{wfout}{DIAGNOSIS READY}\\ free text, within 20 turns};
\node[wfllm,text width=2.0cm]  (ju) at (14.1,-0.95) {\wft{slate}{Judge LLM}\\ same diagnosis as the answer?};
\draw[wfarrow] ([yshift=0.12cm]dr.east) -- node[wflab,above,sloped]{question} (pa.west);
\draw[wfarrow] ([yshift=-0.12cm]dr.east) -- node[wflab,below,sloped]{REQUEST TEST} (me.west);
\draw[wfarrow] (dr.south) -- ++(0,-0.3) -| node[wflab,pos=0.25,below]{stop: declare a diagnosis} (dx.south);
\draw[wfarrow] (dx) -- (ju);
\node[wfin,text width=1.6cm]   (im) at (3.0,-4.6)  {\wft{wfdata}{CXR + question}\\ 1--3 images,\\ six options};
\node[wfllm,text width=2.5cm]  (ag) at (5.9,-4.6)  {\wft{slate}{Meissa-4B orchestrator}\\ calls a tool, or answers when it stops calling};
\node[wftool,text width=3.4cm] (tl) at (9.95,-4.6) {\wft{wftool}{Eight CXR tools}\\ classifier, segmentation, report, CheXagent, MAIRA-2, LLaVA-Med, DICOM, visualiser};
\node[wfout,text width=1.15cm] (an) at (14.85,-4.6) {\wft{wfout}{Answer}\\ A--F};
\draw[wfarrow] (im) -- (ag);
\draw[wfarrow] ([yshift=0.22cm]ag.east) -- node[wflab,above]{tool call} ([yshift=0.22cm]tl.west);
\draw[wfback]  ([yshift=-0.22cm]tl.west) -- ([yshift=-0.22cm]ag.east);
\draw[wfarrow] (ag.north) -- ++(0,0.38) -| node[wflab,pos=0.25,above]{no tool call: answer} (an.north);
\node[wfcall=3.0cm,anchor=south] (c1) at (5.0,2.25)   {\textbf{Answer first.} \manta\ answers; the panel runs only if $P<0.7$};
\node[wfcall=3.0cm,anchor=south] (c2) at (8.9,2.25)   {\textbf{Debate gate.} whether, and to whom, an expert speaks};
\node[wfcall=2.6cm,anchor=south] (c3) at (12.15,2.25) {\textbf{Panel vote.} \manta\ casts the final vote};
\node[wfcall=3.2cm,anchor=north] (c4) at (2.45,-2.45) {\textbf{Stop gate.} \manta\ decides when the doctor is ready to diagnose};
\node[wfcall=3.4cm,anchor=north] (c5) at (7.3,-2.45)  {\textbf{Test menu.} \manta\ picks the next test; no LLM call};
\node[wfcall=3.6cm,anchor=north] (c6) at (5.0,-5.7)   {\textbf{Answer from the image.} \manta\ answers first; the tool agent runs only if $P<0.7$, with a loop breaker on repeated tool calls};
\draw[wfleader] (ro.north west) -- (ro.north west |- c1.south);
\draw[wfleader] (ex.north east) -- (ex.north east |- c2.south);
\draw[wfleader] (mo.north east) -- (mo.north east |- c3.south);
\draw[wfleader] (dr.south west) -- (dr.south west |- c4.north);
\draw[wfleader] (me.south east) -- (me.south east |- c5.north);
\draw[wfleader] (ag.south west) -- (ag.south west |- c6.north);
\wfplug{(ro.north west)}{\iconDecide}
\wfplug{(ex.north east)}{\iconCheck}
\wfplug{(mo.north east)}{\iconDecide}
\wfplug{(dr.south west)}{\iconRoute}
\wfplug{(me.south east)}{\iconRoute}
\wfplug{(ag.south west)}{\iconDecide}
\end{tikzpicture}
\par\vspace{10pt}
{\footnotesize\sffamily
\begin{adjustbox}{max width=\textwidth}\begin{tabular}{@{}l l cc c c@{}}
\toprule
setting & configuration & \mantab & \mantas & LLM tokens & compute 27B / 4B \\
\midrule
panel, MedQA (200) & base & 0.585 & 0.585 & 1.00 & 1.00 / 1.00 \\
 & \pDecide\ answer first, panel if unsure & \best{0.870} & \best{0.690} & \up{0.20} & \up{0.27} / \up{0.13} \\
 & \pDecide\,\pCheck\ $+$ vote and debate gate & 0.865 & 0.665 & \up{0.01} & \up{0.09} / \up{0.03} \\
\addlinespace
panel, PubMedQA (142) & base & 0.768 & 0.768 & 1.00 & 1.00 / 1.00 \\
 & \pDecide\ answer first, panel if unsure & \best{0.852} & \best{0.817} & \up{0.01} & \up{0.19} / \up{0.04} \\
\addlinespace
consultation, OSCE (106) & base & 0.217 & 0.217 & 1.00 & 1.00 / 1.00 \\
 & \pRoute\ stop gate and test menu & \best{0.321} & \best{0.283} & \up{0.18} & \up{0.76} / \up{0.37} \\
\addlinespace
CXR agent, ChestAgentBench (200) & base & 0.525 & 0.525 & 1.00 & 1.00 / 1.00 \\
 & \pDecide\ answer from the image, agent if unsure & 0.765 & \best{0.745} & \up{0.58} & 2.66 / \up{0.80} \\
 & \pDecide\ $+$ loop breaker & \best{0.775} & 0.740 & \up{0.18} & 2.26 / \up{0.47} \\
\bottomrule
\end{tabular}\end{adjustbox}}
\caption{\textbf{Meissa.} A 4B model that runs three published agent designs offline: a multi-agent panel that answers medical questions by
debate and a moderator's vote, a simulated consultation in which a doctor interviews a patient and orders tests before declaring a diagnosis, and a
chest X-ray agent that calls image tools before answering. Red: the decisions that \manta\ takes over. Table: accuracy on leakage-clean items;
Meissa's prompt and generated tokens, and total compute (Meissa and \manta\ FLOPs), relative to the unmodified framework.}
\label{fig:agentic-meissa}
\end{figure}

When \manta\ answers first and the panel is only run below a confidence of 0.7, accuracy increases by 8 to 29 points at 9 to 27\,\% of the
compute, and the wall-clock time decreases from 29.7 to 5.1\,s per question. In the consultation, the stop gate and the typed test menu increase the
accuracy from 0.217 to 0.321, while test requests no longer require an LLM call (a quarter less compute with \mantab, and almost two thirds less with
\mantas). In the chest X-ray agent, answering from the image first adds 21 to 25 points, and becomes a compute saving only with \mantas, since a
27B pass over the images costs more than the 4B agent it replaces. \mantas\ retains most of the gains from control decisions, but loses most of the gain from answering on MedQA (0.690 against 0.870),
suggesting that the 27B model is better suited as the answerer and the 4B model as the controller.

\subsection{Discussion}\label{sec:agentic-lessons}

\paragraph{\pDecide\ Final decisions.} In every framework that ends in a choice among options it
already enumerates, \manta's choice from the same evidence as the LLM improves accuracy by 4 to 37 points: MedRAX $+$0.30
(Section~\ref{sec:agentic-medrax}), Meissa $+$0.29 (MedQA) and $+$0.24 (chest X-ray; Section~\ref{sec:agentic-meissa}), AgentClinic $+$0.29 on
image cases (Appendix~\ref{app:agentic-agentclinic}), MedAgent-Pro $+$0.26 (Appendix~\ref{app:agentic-medagentpro}), MARC $+$0.04 to $+$0.13
(Appendix~\ref{app:agentic-marc}), ClinicalAgents $+$0.06 (Appendix~\ref{app:agentic-clinicalagents}) and MedChain $+$0.03 per stage
(Section~\ref{sec:agentic-medchain}). Averaging \manta's distribution with the LLM's answer, or keeping the LLM's answer unless \manta\ is highly confident, consistently performs
worse than using \manta's choice directly. The only exception is a difficult text benchmark with a strong backbone and the smaller model (MARC on MedQA
with \mantas, $-$0.02). In this case, a cascade is preferable, in which \manta\ answers the items on which it is confident and the LLM answers the
remaining ones.

\paragraph{\pRoute\,\pCheck\ Routing and gating.} When \manta\ routes, stops and gates, the LLM work decreases, and the savings arise from the control logic rather than from
the model size. With \manta\ in control, MedChain retains a quarter of its backbone calls, MedRAX 57\,\% of its GPT-4o cost (36\,\% with typed
findings), MARC 43 to 54\,\%, Meissa's consultation 18\,\% of its tokens, ClinicalAgents 55\,\% of its FLOPs and AgentClinic 75\,\% of its
cost, and all of these savings hold with \mantas. A safe gate has two requirements. First, the decision should
be delivered through the framework's own instruction path rather than by prefilling a terminal token. Second, a blocked action should never be
converted into a stop.

\paragraph{\manta\ without the agent.} On ChestAgentBench, REFUGE and PubMedQA, a single \manta\ call on the
raw input outperforms the full framework (0.805 against 0.435, 0.838 against 0.581 and 0.831 against 0.704). On these tasks, the scaffolding adds cost
and, through its tools, noise: \manta\ after MedRAX's four image tools scores three points below \manta\ on the image alone. Agents nevertheless remain
valuable where information must first be gathered (e.g., AgentClinic's dialogue, TxAgent's live database lookups
(Appendix~\ref{app:agentic-txagent}), or the difficult MedQA items that
Meissa escalates) or where text must be written.

\paragraph{Model size.} \mantas\ retains every compute saving and 50 to 100\,\% of the
accuracy gain. It performs on par with \mantab\ on gates and judges, on image-based answers (ChestAgentBench 0.745 against 0.765; REFUGE 0.756
against 0.744) and on PubMedQA. However, it is clearly weaker when it must answer a knowledge-intensive text question itself (MedQA: 0.690 against
0.870 in Meissa and 0.730 against 0.885 in MARC; accept/reject AUROC in SPARK, Appendix~\ref{app:agentic-spark}: 0.85 against 0.95) and when it reads tool outputs as text (MedRAX:
0.665 against 0.775).

\begin{keyfindings}[Recommendations for framework developers]
\small
\begin{enumerate}[label=\textbf{\arabic*.},leftmargin=1.5em,itemsep=1pt]
\item \textbf{Expose each discrete decision as a set of options} with a one-line description per option. Since \manta\ reads these descriptions,
      new tool catalogues can be used zero-shot.
\item \textbf{Provide the decision model with a compact state} (e.g., the findings so far, the tools used and the open question), ordered from newest
      to oldest and below about 3,000 tokens. Dialogues and traces should be summarized rather than pasted.
\item \textbf{Assign decisions to \manta\ and text generation to the LLM}: tool arguments, reports and explanations remain with the LLM.
\item \textbf{Use the probabilities} as thresholds for gates, for abstention through a ``none of these'' option, and for a cascade back to the
      LLM below a confidence threshold.
\end{enumerate}
\end{keyfindings}

\section{Intended use}\label{sec:discussion}

\manta{} is built for classification of medical images and text at high volume or low latency, where a probability is needed: labelling and
filtering of data collections, cohort building, quality control, and routing, gating and verification steps inside pipelines and agents
(Section~\ref{sec:agentic}). Confident answers can be accepted automatically and the others sent to a person or to a larger model
(Section~\ref{sec:eval-calibration}). On a kind of data or a label set that the training did not cover, accuracy and calibration are lower
(Section~\ref{sec:eval-ood}). \manta{} is a research model, not a medical device.

\section*{Acknowledgements}
\addcontentsline{toc}{section}{Acknowledgements}
\manta{} was trained on Marlowe, Stanford's GPU-based computational instrument, supported by Stanford Data Science and Stanford Research
Computing. Evaluations were also run on the Sherlock cluster of Stanford Research Computing.
\clearpage

\clearpage
\bibliographystyle{plainnat}
\bibliography{bib/references}
\appendix
\section{The prompt}\label{app:prompt}

The request of Section~\ref{sec:model-request} with one image, a text state and three questions is written as the prompt below. The system line is one line in the prompt; it is broken here for the page. The head pools the hidden states over each instruction and over each option object
(the JSON after ``\texttt{OPTION k:}''), and reads the last token after the assistant prefix. \texttt{noul} questions without descriptions get
the two default descriptions shown. In an evaluation the options of a \texttt{choice} question are in a fixed random order.

{\scriptsize
\begin{verbatim}
<|im_start|>system
Read the complete state and schema. Decide every field jointly. Each answer must be exactly one of that field's
allowed options.<|im_end|>
<|im_start|>user
STATE:
<|vision_start|><|image_pad|>...<|image_pad|><|vision_end|>
67-year-old man, 3 days of fever, productive cough, right pleuritic chest pain. SpO2 89 % on room air.

SCHEMA FIELDS:

FIELD 1
ID: diagnosis
TYPE: choice
INSTRUCTION: What is the most likely diagnosis?
ALLOWED OPTIONS:
OPTION 1: {"description":"Pulmonary embolism","option_id":"pulmonary_embolism"}
OPTION 2: {"description":"Community-acquired pneumonia","option_id":"pneumonia"}
OPTION 3: {"description":"Acute decompensated heart failure","option_id":"heart_failure"}
END FIELD

FIELD 2
ID: hypoxemia
TYPE: noul
INSTRUCTION: Does the patient have hypoxemia?
ALLOWED OPTIONS:
OPTION 1: {"description":"The proposition is true or the answer is yes.","option_id":"true"}
OPTION 2: {"description":"The proposition is false or the answer is no.","option_id":"false"}
END FIELD

FIELD 3
ID: severity
TYPE: score
INSTRUCTION: How severe is the illness?
ALLOWED OPTIONS:
OPTION 1: {"description":"mild","option_id":"0"}
OPTION 2: {"description":"moderate","option_id":"1"}
OPTION 3: {"description":"severe","option_id":"2"}
OPTION 4: {"description":"critical","option_id":"3"}
END FIELD

<|im_end|>
<|im_start|>assistant
<think>

</think>

JOINT SCHEMA DECISIONS:
\end{verbatim}
}

\section{Out-of-domain data sets}\label{app:ood}

\begin{table}[H]
\centering\footnotesize\sffamily
\caption{\textbf{The 18 out-of-domain medical data sets, full test split.} Accuracy in \% of \mantab, \mantas{} and Clef with open weights,
for task and acquisition questions (Section~\ref{sec:eval-kinds}). Bold: best of the three models on the task questions.}\label{tab:ood-kinds}
\begin{adjustbox}{max width=\textwidth}
\begin{tabular}{@{}L{2.9cm}L{3.3cm}L{4.4cm}rrrrrrrr@{}}
\toprule
 & & & \multicolumn{4}{c}{\textbf{Task questions}} & \multicolumn{4}{c}{\textbf{Acquisition questions}}\\
\cmidrule(lr){4-7}\cmidrule(l){8-11}
\textbf{Data set} & \textbf{Images} & \textbf{Task} & \textbf{$n$} & \textbf{27B} & \textbf{4B} & \textbf{Clef} & \textbf{$n$} & \textbf{27B} & \textbf{4B} & \textbf{Clef}\\
\midrule
BBBC054 & microscopy (microglia) & morphology of a boxed cell & 10,178 & 34.8 & \best{45.3} & 29.3 & 4,818 & 85.5 & 94.1 & 39.3\\
BioImLab Q-band & chromosome images & chromosome class (24) & 5,473 & \best{7.6} & 6.3 & 4.7 & 5,000 & 99.7 & 94.4 & 46.8\\
CADICA & coronary angiography & lesion present; stenosis degree & 7,627 & 51.3 & \best{56.2} & 39.8 & 12,630 & 99.3 & 99.8 & 99.9\\
CQ500 & head CT & haemorrhage type and region & 17,048 & \best{51.4} & 51.0 & 36.3 & 36,582 & 76.7 & 75.1 & 82.3\\
CytoImageNet & microscopy & cell type; labelled structure & 9,603 & \best{6.1} & 5.9 & \best{6.1} & 3,286 & 72.6 & 81.1 & 55.1\\
DSAD & laparoscopy & abdominal structure in a region & 21,070 & \best{35.8} & 23.8 & 21.5 & 13,920 & 79.0 & 80.4 & 83.7\\
FETAL\_PLANES\_DB & fetal ultrasound & standard plane & 11,921 & 56.5 & 57.4 & \best{58.7} & 3,849 & 73.0 & 78.1 & 57.6\\
FPUS23 & fetal ultrasound (phantom) & pose, plane, structure in a box & 8,762 & \best{44.7} & 43.8 & 41.1 & 581 & 100.0 & 100.0 & 59.4\\
GastroVision & GI endoscopy & finding or landmark & 7,993 & 43.0 & \best{44.9} & 42.1 & 4,997 & 99.9 & 99.9 & 95.9\\
GRAZPEDWRI-DX & paediatric wrist X-ray & fracture; findings & 140,065 & \best{83.1} & 81.1 & 75.6 & 9,264 & 85.0 & 93.5 & 94.3\\
LIVECell & phase-contrast microscopy & cell line; cell count & 6,889 & \best{40.9} & 39.2 & 28.5 & 7,606 & 52.7 & 51.5 & 99.8\\
MLL23 & blood smear & cell type (18) & 9,073 & \best{55.0} & 32.0 & 34.8 & 2,236 & 100.0 & 100.0 & 99.9\\
Nerthus & colonoscopy & bowel preparation score & 1,344 & \best{51.6} & 43.7 & 46.8 & 1,199 & 100.0 & 100.0 & 99.8\\
Object-CXR & chest X-ray & foreign object; count & 13,469 & \best{60.7} & 57.6 & 47.2 & 5,000 & 99.2 & 99.8 & 99.4\\
OLIVES & retinal OCT & biomarkers present; disease & 136,031 & 74.4 & 69.7 & \best{78.5} & 0 &  &  & \\
RIDIRP & retinal images of infants & retinopathy of prematurity; plus disease & 10,797 & \best{77.6} & 74.9 & 72.2 & 9,028 & 100.0 & 100.0 & 100.0\\
RSNA Bone Age & hand X-ray & bone-age group & 14,036 & 46.8 & 32.3 & \best{54.5} & 15,000 & 100.0 & 99.9 & 100.0\\
Tseng metaphase set & chromosome images & chromosome class; karyotype; count & 40,392 & 12.9 & 19.1 & \best{21.4} & 10,000 & 99.7 & 100.0 & 99.8\\
\midrule
Mean over data sets & & & & 46.4 & 43.6 & 41.1 & & & & \\
All questions pooled & & & 471,771 & 62.2 & 59.5 & 59.4 & 144,996 & 86.7 & 87.4 & 87.2\\
\bottomrule
\end{tabular}

\end{adjustbox}
\end{table}

\section{Full test split}\label{app:breakdown}

\begin{table}[H]
\centering\footnotesize\sffamily
\caption{\textbf{Full test split.} Accuracy in \% / NLL / ECE-15. Clef: open weights, same questions, same option order.}\label{tab:full-test}
\begin{tabular}{@{}L{6.2cm}rrrr@{}}
\toprule
\textbf{Questions} & \textbf{$n$} & \textbf{\mantab} & \textbf{\mantas} & \textbf{Clef (open weights)}\\
\midrule
In-domain: all & 2,650,862 & 89.7 / 0.343 / 0.023 & 89.1 / 0.359 / 0.027 & 70.3 / 0.832 / 0.031\\
\quad medical image & 1,897,363 & 89.9 / 0.362 / 0.028 & 89.6 / 0.368 / 0.031 & 66.0 / 0.961 / 0.036\\
\quad medical text & 118,052 & 83.0 / 0.457 / 0.040 & 80.5 / 0.528 / 0.050 & 73.0 / 0.728 / 0.073\\
\quad general image & 210,182 & 90.5 / 0.272 / 0.019 & 89.6 / 0.296 / 0.020 & 85.1 / 0.433 / 0.030\\
\quad general text & 425,265 & 90.2 / 0.264 / 0.003 & 89.0 / 0.302 / 0.006 & 81.7 / 0.484 / 0.028\\
\midrule
Out-of-domain: medical image (18 data sets) & 616,767 & 67.9 / 1.006 / 0.112 & 66.0 / 1.173 / 0.131 & 66.0 / 0.972 / 0.027\\
Out-of-domain: general image (CIFAR-10) & 10,200 & 97.1 / 0.108 / 0.033 & 97.9 / 0.097 / 0.041 & 94.1 / 0.239 / 0.073\\
Out-of-domain: general text (DynaSent) & 12,319 & 87.8 / 0.314 / 0.013 & 85.3 / 0.363 / 0.014 & 83.7 / 0.407 / 0.023\\
\bottomrule
\end{tabular}

\end{table}

\begin{table}[H]
\centering\footnotesize\sffamily
\caption{\textbf{\mantab{} on the in-domain medical image questions, by modality} (modalities with at least 1,000 test questions). Balanced
accuracy: the mean of the per-class accuracies.}\label{tab:breakdown-modality}
\begin{tabular}{@{}L{6.4cm}rrrrr@{}}
\toprule
\textbf{Modality} & \textbf{$n$} & \textbf{Accuracy} & \textbf{Balanced acc.} & \textbf{NLL} & \textbf{ECE-15}\\
\midrule
computed tomography & 498,713 & 95.3 & 89.2 & 0.127 & 0.012\\
light microscopy & 244,104 & 82.0 & 78.0 & 0.448 & 0.022\\
magnetic resonance imaging & 214,069 & 94.6 & 90.2 & 0.149 & 0.007\\
optical imaging & 176,694 & 90.1 & 85.6 & 0.377 & 0.034\\
X-ray & 172,935 & 92.0 & 88.6 & 0.243 & 0.026\\
figures and captions (no single modality) & 145,905 & 93.1 & 87.8 & 0.178 & 0.007\\
endoscopy & 103,216 & 88.5 & 81.0 & 0.464 & 0.043\\
biomedical figure (mixed) & 70,394 & 78.2 & 75.4 & 0.546 & 0.018\\
digital pathology & 61,613 & 86.7 & 74.6 & 0.362 & 0.014\\
fluorescence microscopy & 58,408 & 62.7 & 69.3 & 3.332 & 0.315\\
histopathology & 40,104 & 94.3 & 93.5 & 0.163 & 0.015\\
lung sounds (spectrogram) & 29,639 & 84.7 & 55.1 & 0.518 & 0.058\\
ultrasound & 21,159 & 96.1 & 94.9 & 0.098 & 0.005\\
radiology & 13,718 & 91.1 & 82.2 & 0.245 & 0.009\\
clinical photography & 11,766 & 78.8 & 61.4 & 0.535 & 0.024\\
electrocardiography & 11,255 & 84.8 & 59.5 & 0.472 & 0.029\\
cytology & 10,627 & 97.2 & 75.6 & 0.088 & 0.004\\
radiology (mixed) & 6,033 & 92.5 & 84.1 & 0.225 & 0.009\\
microscopy & 2,215 & 91.7 & 75.8 & 0.256 & 0.019\\
angiography & 1,942 & 93.9 & 92.4 & 0.163 & 0.008\\
electron microscopy & 1,936 & 81.7 & 77.4 & 0.535 & 0.034\\
\bottomrule
\end{tabular}

\end{table}

\section{Compared models}\label{app:models}

\begin{table}[H]
\centering\footnotesize\sffamily
\caption{\textbf{Evaluated versions.} The API models were called between 4 and 8 November 2026. Open weights: the public weights of the
evaluated version, from the builders' model cards and documentation (checked on 9 November 2026).}\label{tab:models}
\begin{adjustbox}{max width=\textwidth}
\begin{tabular}{@{}L{3.6cm}L{6.6cm}L{4.6cm}@{}}
\toprule
\textbf{Name in the tables} & \textbf{Evaluated version (provider)} & \textbf{Open weights}\\
\midrule
\multicolumn{3}{@{}l}{\emph{Decision models}}\\
clef & cloudflare/clef (Cloudflare) & Cloudflare/clef\\
clef-flash & cloudflare/clef-flash (Cloudflare) & Cloudflare/clef-flash\\
Clef (open weights) & the open Clef weights on our GPUs, \manta{} evaluation code & Cloudflare/clef\\
clef-omni & cloudflare/clef-omni-20261009 (Cloudflare) & Cloudflare/clef-omni\\
drex-max & nace-ai/drex-max-20261016 (DeepInfra) & \\
drex-v1.5 & nace-ai/drex-v1.5-20261009 (DeepInfra) & nace-ai/drex-v1.5\\
drex-v2.0 & nace-ai/drex-v2.0-20261009 (DeepInfra) & nace-ai/drex-v2.0\\
elephant-1 & baseten/elephant-1-20261021 (BaseTen) & baselabs/elephant-1\\
gpt-6-luna (decisions) & openai/gpt-6-luna-decisions-20261006 (OpenAI) & \\
jev-1.13 & typesafe/jev-1.13-20260917 (TypeSafe) & \\
jev-1.14 & typesafe/jev-1.14-20261014 (TypeSafe) & \\
joey-1 & baseten/joey-1-20261029 (BaseTen) & baselabs/joey-1\\
kev-4b & jaredpalmer/kev-4b-20260924 (Phala) & jaredpalmer/kev-4b\\
liquid-d1 & liquid/d1-20260930 (Liquid) & \\
liquid-d1-ultra & liquid/d1-ultra-20261015 (Liquid) & \\
liquid-d1.1 & liquid/d1.1-20261027 (Liquid) & \\
mammoth-1 & baseten/mammoth-1-20261021 (BaseTen) & baselabs/mammoth-1\\
mercury-decide & inception/mercury-decide-20260930 (Inception) & \\
microsoft-decision-1 & microsoft/microsoft-decision-1-20261009 (Azure) & \\
morph-reflex & morph/reflex-20261103 (Morph) & \\
pplx-decider-flash-v1.2 & perplexity/pplx-decider-flash-v1.2-20261016 (Perplexity) & perplexity-ai/pplx-decider-flash-v1.2\\
pplx-decider-v1.2 & perplexity/pplx-decider-v1.2-20261016 (Perplexity) & perplexity-ai/pplx-decider-v1.2\\
solar-decide & upstage/solar-decide-20260928 (Upstage) & \\
solar-decide-flash & upstage/solar-decide-flash-20261008 (Upstage) & \\
tev1-4b & togethercomputer/tev1-4b-experimental-20260923 (Together) & togethercomputer/Tev1-4B-experimental\\
\multicolumn{3}{@{}l}{\emph{Chat models}}\\
claude-sonnet-5.5 & anthropic/claude-sonnet-5.5 (Google) & \\
gemini-3.8-flash & google/gemini-3.8-flash (Google) & \\
gpt-6-luna-chat & openai/gpt-6-luna (Azure) & \\
medgemma-27b & google/medgemma-27b-it\,@\,2d3e00ea38b50018bf5dd3aa1009457cd2d5a48f (run on our GPUs with vLLM) & google/medgemma-27b-it\\
\bottomrule
\end{tabular}

\end{adjustbox}
\end{table}
\clearpage

\section{Agentic frameworks: run details}\label{app:agentic-runs}

\subsection{Runs}
\begin{table}[H]
\centering\footnotesize\sffamily
\caption{Benchmark, items, backbone and leakage control of every run in Section~\ref{sec:agentic}. ``Local'' backbones were served on the cluster; API
backbones were reached through the metering proxy.}
\begin{adjustbox}{max width=\textwidth}\begin{tabular}{@{}L{2.3cm}L{3.6cm}L{1.3cm}L{3.5cm}L{4.4cm}@{}}
\toprule
framework & benchmark (items) & MANTA & backbone & leakage control \\
\midrule
TxAgent & released human-eval MCQs (200) & 27B, 4B & TxAgent-T1 8B, local; 211 live tools & not a MANTA source; none removed \\
Meissa FW\,III & MedQA official test (200); PubMedQA (200, 142 clean) & 27B, 4B & Meissa-4B, local & 58 PubMedQA items in MANTA training removed \\
Meissa FW\,IV & MedAgentSim OSCE (200, 106 clean) & 27B, 4B & Meissa-4B, local & 94 scenarios with train-derived source questions removed \\
Meissa FW\,I & ChestAgentBench (200) & 27B, 4B & Meissa-4B, local; 8 CXR tools & not a MANTA source \\
MedRAX & ChestAgentBench, random 200 of 2,500 & 27B, 4B & GPT-4o (API); 6 CXR tools local & not a MANTA source \\
MedChain & MedChain test, 200 image-complete cases & 27B, 4B & Qwen2.5-VL-7B, local & not a MANTA source \\
ClinicalAgents & MedChain (same 200); MedQA, PubMedQA, MedBullets, PathVQA (200 each) & 27B, 4B & Qwen2.5-VL-7B + Meissa-4B, local & MedChain, MedBullets not sources; PathVQA test split held out; PubMedQA reported on all 200 \\
AgentClinic & NEJM-ext image cases (120) & 27B, 4B & GPT-4o doctor/patient; gpt-4o-mini measurement/moderator & MedQA-ext scenarios excluded (train-derived) \\
MARC & MedQA (200); PubMedQA (200, 142 clean); 500 healthy CT reports & 27B, 4B & Gemini 2.5 Flash (API); MedGemma-1.5-4B local & 58 PubMedQA items removed \\
MedAgent-Pro & REFUGE test, stratified 200 (40 glaucoma); image-only on 400 & 27B, 4B & GPT-4o (API); SAM adapters local & REFUGE train/val (in MANTA training) not used \\
ClinSeekAgent & AgentEHR-Bench (150, 30 per task) & 27B, 4B & ClinSeek-35B-A3B, local; EHR tools & MIMIC-IV, local only \\
SPARK & released idea databases: 3,000 pairs, 1,170 reviews & 27B, 4B & gpt-5-mini labels (API) & text only \\
\bottomrule
\end{tabular}\end{adjustbox}
\end{table}

\subsection{Compute accounting}
For API backbones the cost is the provider's reported price per call, summed per configuration; calls and tokens are the proxy's counts. For local backbones the
FLOP estimate is $2 \times$ parameters per token for prompt and generated tokens plus the attention term, for every model in the configuration (backbone, rollout
model, MANTA); MANTA has no generated tokens. The TxAgent figures use the prefix-cache hit rate measured in its runs (37\,\%). MANTA's wall time per
decision was 0.1 to 0.25\,s (27B) and about 0.05\,s (4B) on one H100.

Every configuration of every framework, with both \manta\ sizes, is in Appendix~\ref{app:agentic-frameworks}.

\clearpage
\makeatletter\setlength{\@fptop}{0pt}\setlength{\@fpbot}{0pt plus 1fil}\makeatother
\renewcommand{\topfraction}{0.9}\renewcommand{\floatpagefraction}{0.8}\renewcommand{\textfraction}{0.08}
\section{Agentic frameworks: per-framework results}\label{app:agentic-frameworks}

This appendix describes the seven frameworks of Section~\ref{sec:agentic} that are not among the case studies of Section~\ref{sec:agentic-cases}
(MedRAX, MedChain and Meissa), in the format of those case studies: the
framework and its evaluation setup, its published workflow with the decisions that \manta\ takes over (\pRoute\ route, \pRank\ rank, \pRead\ read,
\pCheck\ check, \pDecide\ decide), the results for both \manta\ sizes, and the findings. The tables list the unmodified framework and the
configurations that improved accuracy or reduced compute. Configurations with incomplete runs are reported on the completed items and are marked
in the table.

\subsection{TxAgent}\label{app:agentic-txagent}

TxAgent~\citep{gao2025txagent} answers therapeutic questions (dosing, contraindications, interactions, indications) by looking facts up in live
databases rather than from memory. Its orchestrator, a fine-tuned Llama-3.1-8B, runs a thought--action loop: at each round it writes a short
reasoning text, then either calls one or more of 211 API tools (openFDA drug-label sections, Open Targets, Monarch), asks a retriever for more
tools (ToolRAG embeds the thought and appends the ten nearest tools to the menu), or emits a final answer. The menu starts empty, so the first round
is always a retrieval; the context grows with every tool result, and a round cap forces a final answer. The paper reports 93.8\,\% on its DrugPC
set against 76.4\,\% for GPT-4o. We ran 200 multiple-choice questions from the released evaluation set with the paper's own 8B agent served
locally and the 211 live tools. Two runs of the unmodified agent differ by 17 of 200 answers (0.665 and 0.670), so differences under four points
are noise.

\begin{figure}[!htbp]
\centering
\begin{tikzpicture}[x=1cm,y=1cm]
\node[wfin,text width=1.9cm]   (q) at (1.05,0)    {\wft{wfdata}{Therapeutic question}\\ multiple choice,\\ dosing, interactions, indications};
\node[wfllm,text width=2.9cm]  (o) at (4.35,0)    {\wft{slate}{TxAgent-T1 orchestrator}\\ Llama-3.1-8B: writes a thought, then finishes, retrieves tools or calls a tool};
\node[wftool,text width=3.1cm] (r) at (8.95,0.92)  {\wft{wftool}{ToolRAG retriever}\\ embeds the thought and adds the ten nearest tools to the menu};
\node[wftool,text width=3.1cm] (t) at (8.95,-0.92) {\wft{wftool}{211 live API tools}\\ openFDA label sections, Open Targets, Monarch};
\node[wfout,text width=1.5cm]  (y) at (14.75,0)   {\wft{wfout}{Final answer}\\ one letter};
\draw[wfarrow] (q) -- (o);
\draw[wfarrow] ([yshift=0.25cm]o.east) -- node[wflab,above,sloped,pos=0.45]{retrieve tools} (r.west);
\draw[wfarrow] ([yshift=-0.25cm]o.east) -- node[wflab,below,sloped,pos=0.45]{tool call} (t.west);
\draw[wfback]  (7.3,0) -- node[wflab,above,pos=0.4]{results} (o.east);
\draw[wfarrow] (o.north) -- ++(0,1.0) -| node[wflab,pos=0.25,above]{finish, or round cap (20 rounds)} (y.north);
\node[wfcall=3.9cm,anchor=north] (c1) at (3.6,-1.4)  {\textbf{Stop-or-continue gate.} before each round \manta\ reads a digest of the evidence and decides: finish, retry, one of six tools or retrieve new tools; a confident choice is prefilled and the LLM only writes the drug name};
\node[wfcall=2.7cm]              (c2) at (12.2,0.82)  {\textbf{Tool re-ranking.} \manta\ keeps only the relevant tools among the ten retrieved (2.7 of 10)};
\draw[wfleader] (o.south west) -- (o.south west |- c1.north);
\draw[wfleader] (r.east) -- (c2.west);
\wfplug{(o.south west)}{\iconRoute}
\wfplug{(r.east)}{\iconRank}
\end{tikzpicture}
\par\vspace{10pt}
{\footnotesize\sffamily
\begin{tabular}{@{}l cc c cc@{}}
\toprule
 & \multicolumn{2}{c}{accuracy} & LLM tokens & \multicolumn{2}{c}{total FLOPs} \\ \cmidrule(lr){2-3}\cmidrule(lr){5-6}
configuration & \mantab & \mantas & both sizes & \mantab & \mantas \\
\midrule
base: TxAgent as published & 0.670 & 0.670 & 1.00 & 1.00 & 1.00 \\
\pRank\ tool re-ranking & 0.675 & 0.685 & \up{0.75} & 1.02 & \up{0.79} \\
\pRoute\ stop-or-continue gate & 0.675 & 0.680 & \up{0.81--0.90} & 1.58 & 1.02 \\
\pRoute\,\pRank\ gate and re-ranking & 0.660 & \best{0.725} & \up{0.70--0.74} & 1.76 & \up{0.86} \\
\bottomrule
\end{tabular}}
\caption{\textbf{TxAgent.} A fine-tuned 8B orchestrator answers therapeutic multiple-choice questions by writing a thought and then retrieving
tools, calling one of 211 live APIs, or finishing. Red: the decisions that \manta\ takes over, and what \manta\ does at each. Table: accuracy on
200 questions; TxAgent's own prompt and generated tokens relative to the unmodified agent (19.1k per question); total FLOPs of the agent and
\manta\ relative to the unmodified agent, with the measured 37\,\% prefix-cache hit rate.}
\label{fig:txagent}
\end{figure}

\pRoute\ \textbf{Stop-or-continue gate.} Before every round after the first, \manta\ reads a digest of the evidence (at most 1,000 characters per
tool result) and answers whether the evidence is sufficient, how good it is and what should happen next: finish, retry a failed lookup, one of six
label-section tools, or retrieve new tools. If ``finish'' has probability $\ge 0.6$ the LLM continues after a prefilled ``I can now provide the
final answer''; if a specific tool has $\ge 0.5$ the tool call is prefilled and the LLM only writes the drug name. Below the thresholds the round
runs unchanged.
\pRank\ \textbf{Tool re-ranking.} When the retriever returns ten candidate tools, \manta\ scores them against the question and the agent's thought
and keeps those with probability $\ge 0.05$ (2.7 per retrieval instead of 10), which shortens every later prompt, since every tool kept costs about
120 prompt tokens per round. A third plug-in, a triage of each tool result with an automatic retry of empty lookups, changed nothing (26 retries in
200 questions, four of them useful) and is omitted.

The two control plug-ins remove 25 to 30\,\% of TxAgent's tokens without hurting accuracy, and with \mantas\ the combination reaches 0.725
against 0.670 (23 answers fixed, 12 broken; suggestive rather than significant at this sample size). With \mantab, the decision model's own cost
(50 to 370 TFLOP per question) outweighs what it saves, so this is a framework for the small model. The lesson from the corrected gate generalises:
a gate must never convert a blocked action into a stop.

\subsection{ClinicalAgents}\label{app:agentic-clinicalagents}

ClinicalAgents~\citep{ge2026clinicalagents} runs the same five MedChain stages, but instead of a fixed order a Monte-Carlo tree search decides
what to do next (Figure~\ref{fig:clinicalagents}). Five stage agents (referral, doctor, imaging, diagnosis, treatment) write into a shared working
memory; at each step a planning LLM scores the allowed actions, a separate rollout LLM plays out the short-term consequences of the best
candidates, a verifier lists the evidence still missing, and a backtracking decision can restore an earlier state when the leading hypothesis
loses confidence. The reward combines the change in missing evidence with the change in the agents' self-reported confidence. The paper reports
0.51 on MedChain against 0.45 for its backbone alone, at about 23k tokens and 369\,s per case, and extends the design to question answering with
an experience memory of solved questions. We ran the same 200 MedChain cases as for MedChain (Section~\ref{sec:agentic-medchain}) with the released code (K=3,
N=2 rollouts, 8 search steps), Qwen2.5-VL-7B as agents, planner and judge, and Meissa-4B as the required second model for rollouts; compute is the
FLOP count of all three models. For the question-answering variant, whose code is not released, we re-implemented the paper's agent and ran 200
questions each from MedQA, PubMedQA, MedBullets and PathVQA.

\begin{figure}[!htbp]
\centering
\begin{tikzpicture}[x=1cm,y=1cm]
\node[wfin,text width=2.1cm,minimum height=2.4cm] (m) at (1.3,0.7) {\wft{wfdata}{Working memory}\\ patient, hypotheses with confidences, exams ordered, imaging, diagnosis};
\node[wfllm,text width=2.6cm,minimum height=0.85cm] (pl) at (5.0,1.7)  {\wft{slate}{Planning LLM}\\ scores the allowed actions};
\node[wfllm,text width=2.6cm,minimum height=0.85cm] (si) at (5.0,0.7)  {\wft{slate}{Rollout LLM}\\ plays out the best candidates};
\node[wfllm,text width=2.6cm,minimum height=0.85cm] (ve) at (5.0,-0.3) {\wft{slate}{Verifier LLM}\\ lists the missing evidence};
\node[wfctrl,text width=2.0cm,minimum height=2.4cm,rounded corners=4pt] (ts) at (8.9,0.7) {\wft{stone}{Tree search}\\ reward: change in missing evidence and in confidence; PUCT picks the next action};
\node[wfctrl,text width=2.2cm,minimum height=0.7cm] (bk) at (12.1,1.5) {\wft{stone}{Backtrack}\\ restores an earlier memory state};
\foreach \n in {pl,si,ve} {\draw[wfarrow] (m.east |- \n.west) -- (\n.west); \draw[wfarrow] (\n.east) -- (\n.east -| ts.west);}
\draw[wfback] (ts.east |- bk.west) -- (bk.west);
\foreach \k/\x/\ti/\su in {1/2.2/Referral/{department, sub-department}, 2/4.75/Doctor/{hypotheses, exam orders}, 3/7.3/Imaging/impression text,
                           4/9.85/Diagnosis/free text, 5/12.4/Treatment/11 items}
  \node[wfllm,text width=2.25cm,minimum height=0.95cm] (s\k) at (\x,-2.0) {\wft{slate}{\ti}\\ \su};
\node[wfout,text width=1.3cm,minimum height=0.95cm] (y) at (15.0,-2.0) {\wft{wfout}{Score}\\ mean of five stages};
\draw[wfarrow] (ts.south) -- (8.9,-1.15);
\draw[line width=0.9pt,draw=stone] (2.2,-1.15) -- (12.4,-1.15);
\foreach \k in {1,...,5} \draw[wfarrow] (s\k.north |- 0,-1.15) -- (s\k.north);
\node[wflab,above right] at (9.05,-1.15) {runs one stage agent per step};
\node[wflab,above right] at (1.45,-1.15) {outputs written back to memory; loop until treatment, or eight steps};
\draw[wfback] (2.2,-1.15) -- (1.3,-1.15) -- (m.south);
\draw[wfarrow] (s5) -- (y);
\node[wfcall=3.6cm,anchor=south] (c1) at (5.6,2.55)  {\textbf{Action policy.} \manta's probability over the allowed actions is the policy; at $P\ge 0.6$ the action runs directly and the rollouts are skipped};
\node[wfcall=3.5cm,anchor=south] (c3) at (12.9,2.55) {\textbf{Backtrack gate.} ``is the leading hypothesis still supported?'' replaces the free-text trigger that fired in 190 of 200 cases};
\node[wfcall=10.4cm,anchor=north] (c2) at (8.4,-2.85) {\textbf{Typed stage outputs.} \manta\ chooses the referral, the examinations and the treatment (yes / no per item) instead of the agents' written text; hypotheses, imaging impression and diagnosis stay with the LLM};
\draw[wfleader] (pl.north east) -- (pl.north east |- c1.south);
\draw[wfleader] (bk.north east) -- (bk.north east |- c3.south);
\foreach \k in {1,2,5} \draw[wfleader] (s\k.south east) -- (s\k.south east |- c2.north);
\wfplug{(pl.north east)}{\iconRoute}
\wfplug{(bk.north east)}{\iconCheck}
\wfplug{(s1.south east)}{\iconDecide}\wfplug{(s2.south east)}{\iconDecide}\wfplug{(s5.south east)}{\iconDecide}
\end{tikzpicture}
\par\vspace{10pt}
{\footnotesize\sffamily
\begin{tabular}{@{}l l cc c@{}}
\toprule
setting & configuration & \mantab & \mantas & compute 27B / 4B \\
\midrule
MedChain (200 cases) & base: ClinicalAgents & 0.418 & 0.418 & 1.00 / 1.00 \\
 & \pRoute\ action policy & 0.419 & 0.418 & \up{0.55} / \up{0.57} \\
 & \pCheck\ backtrack gate & 0.434 & 0.435 & 2.53 / 2.81 \\
 & \pDecide\ typed stage outputs & 0.479 & 0.448 & 1.81 / \up{0.97} \\
 & \pRoute\,\pCheck\,\pDecide\ all three & \best{0.510} & \best{0.467} & 1.39 / \up{0.94} \\
\addlinespace
QA, MedQA (200) & base: question-answering agent & 0.535 & 0.535 & 1.00 / 1.00 \\
 & \pCheck\,\pDecide\ answer check and answer choice & \best{0.765} & \best{0.595} & 4.78 / 1.25 \\
QA, PubMedQA (200) & base & 0.665 & 0.665 & 1.00 / 1.00 \\
 & \pCheck\,\pDecide\ answer check and answer choice & \best{0.775} & \best{0.740} & 4.72 / 1.26 \\
QA, MedBullets (200) & base & 0.560 & 0.560 & 1.00 / 1.00 \\
 & \pCheck\,\pDecide\ answer check and answer choice & \best{0.830} & \best{0.655} & 4.91 / 1.24 \\
QA, PathVQA (200) & base & 0.695 & 0.695 & 1.00 / 1.00 \\
 & \pCheck\,\pDecide\ answer check and answer choice & \best{0.775} & \best{0.810} & 2.75 / \up{0.67} \\
\bottomrule
\end{tabular}}
\caption{\textbf{ClinicalAgents.} A tree search over the five MedChain stages: a planning LLM scores the allowed actions, a rollout LLM
simulates their consequences, a verifier lists the missing evidence, and a backtrack step can restore an earlier memory state; the chosen stage
agent writes its output back to the memory. Red: the decisions that \manta\ takes over. Table: MedChain average over the five stages on 200 cases,
and accuracy of the question-answering variant on 200 questions per benchmark; total FLOPs of all models relative to the unmodified framework.}
\label{fig:clinicalagents}
\end{figure}

\pDecide\ \textbf{Typed stage outputs.} Referral (17 departments, then sub-departments), examinations (19 yes/no) and treatment (11 yes/no) are
decided by \manta; hypotheses, imaging impressions and the diagnosis text stay with the agents. \pRoute\ \textbf{Action policy.} \manta's
probability over the rule-filtered next actions is used as the policy: above 0.6 the action is executed without the simulation rollouts; below it
the original search runs. Using the same probabilities only as search priors, with the rollouts kept, changed neither accuracy nor cost and is
omitted. \pCheck\ \textbf{Backtrack gate.} The original backtracks whenever the free-text verifier lists anything missing, which in our base run
happened in 190 of 200 cases and consumed the step budget before imaging, diagnosis and treatment ran (only 10 cases reached treatment). \manta's
five-level support score for the leading hypothesis and a continue / backtrack choice replace that trigger. \pCheck\,\pDecide\ \textbf{Answer
check and answer choice} (question answering). \manta\ judges ``is the proposed answer correct?'' instead of the LLM verifier, and chooses the
final option from the question, the retrieved solved questions and the expert's reasoning.

The typed outputs give the largest single gain, and \mantab\ is clearly the better decision maker for these knowledge-heavy menus ($+$0.061
against $+$0.029). The two control plug-ins are the ones that fix the framework: the gate restores the planned workflow (treatment is reached in
196 instead of 10 cases, and imaging actually runs), and the policy pays for it by skipping most rollouts, so the full configuration runs in half
the wall-clock time of base (48 against 94 minutes per configuration) at base compute with \mantas\ and 1.4$\times$ with \mantab. In the question-answering
variant \manta\ as the answerer gains 6 to 27 points, but there it is effectively a 27B answerer measured against a 7B agent at four times the
FLOPs; the 4B version is the fair comparison ($+$6 to $+$12 points at 1.25$\times$ the FLOPs on text, 0.67$\times$ on pathology images).

\subsection{AgentClinic}\label{app:agentic-agentclinic}

AgentClinic~\citep{schmidgall2024agentclinic} turns a case into a dialogue (Figure~\ref{fig:agentclinic}): a doctor LLM has 20 turns to question
a patient LLM, order tests from a measurement LLM (``REQUEST TEST:'') and announce a diagnosis (``DIAGNOSIS READY:''), which a moderator LLM
compares with the answer. Routing between the agents is plain keyword matching; on the NEJM image cases the doctor also sees the image. The
benchmark's point is that accuracy collapses when a model must gather its own information: the paper reports 37\,\% on NEJM images for
GPT-4-vision, and accuracy that rises with the number of turns, so stopping at the right moment and ordering the right test are the levers. We
ran all 120 NEJM-ext image cases with GPT-4o as doctor and patient (the paper's main backbone) and gpt-4o-mini as measurement and moderator
agents, the image shown on every turn and 20 turns; the paper's MedQA-derived scenarios were excluded because their source questions are in
\manta's training data. During one 20-minute window the API key's spending limit was reached, and the configurations that ran at that moment are reported on
the scenarios that completed cleanly.

\begin{figure}[!htbp]
\centering
\begin{tikzpicture}[x=1cm,y=1cm]
\node[wfin,text width=1.9cm]  (c)  at (1.05,0)  {\wft{wfdata}{NEJM case}\\ image, hidden facts,\\ five options};
\node[wfllm,text width=2.6cm] (dr) at (4.25,0)  {\wft{slate}{Doctor LLM (GPT-4o)}\\ asks a question, orders a test or declares a diagnosis};
\node[wfllm,text width=2.3cm,minimum height=0.7cm] (pa) at (8.05,0.55)  {\wft{slate}{Patient LLM}\\ answers in character};
\node[wfllm,text width=2.3cm,minimum height=0.7cm] (me) at (8.05,-0.55) {\wft{slate}{Measurement LLM}\\ returns the test result};
\node[wfout,text width=2.1cm] (dx) at (11.55,0) {\wft{wfout}{DIAGNOSIS READY}\\ free text, within 20 turns};
\node[wfllm,text width=1.9cm] (mo) at (14.6,0)  {\wft{slate}{Moderator LLM}\\ same diagnosis as the answer?};
\draw[wfarrow] (c) -- (dr);
\draw[wfarrow] ([yshift=0.15cm]dr.east) -- node[wflab,above,sloped]{question} (pa.west);
\draw[wfarrow] ([yshift=-0.15cm]dr.east) -- node[wflab,below,sloped]{REQUEST TEST} (me.west);
\draw[wfarrow] (dr.north) -- ++(0,0.5) -| node[wflab,pos=0.25,above]{stop: declare a diagnosis} (dx.north);
\draw[wfarrow] (dx) -- (mo);
\node[wfcall=3.7cm,anchor=north] (c1) at (3.3,-1.35)  {\textbf{Stop gate and test menu.} from the third turn \manta\ decides whether the doctor is ready to diagnose or stuck, and which test to order next; test turns need no LLM call};
\node[wfcall=3.3cm,anchor=north] (c2) at (10.4,-1.35) {\textbf{Diagnosis choice.} \manta\ chooses among the five published options from the image and the dialogue; replaces the doctor's text when $P\ge 0.5$};
\node[wfcall=2.9cm,anchor=north] (c3) at (14.2,-1.35) {\textbf{Correctness judge.} \manta\ scores ``same disease?'' next to the moderator};
\draw[wfleader] (dr.south west) -- (dr.south west |- c1.north);
\draw[wfleader] (dx.south west) -- (dx.south west |- c2.north);
\draw[wfleader] (mo.south east) -- (mo.south east |- c3.north);
\wfplug{(dr.south west)}{\iconRoute}
\wfplug{(dx.south west)}{\iconDecide}
\wfplug{(mo.south east)}{\iconCheck}
\end{tikzpicture}
\par\vspace{10pt}
{\footnotesize\sffamily
\begin{tabular}{@{}l cc cc@{}}
\toprule
 & \multicolumn{2}{c}{accuracy} & \multicolumn{2}{c}{GPT-4o cost} \\ \cmidrule(lr){2-3}\cmidrule(lr){4-5}
configuration & \mantab & \mantas & \mantab & \mantas \\
\midrule
base: GPT-4o doctor & 0.158 & 0.167$^\ddagger$ & 1.00 & 1.00 \\
\pRoute\ stop gate and test menu & 0.217 & 0.228$^\dagger$ & 0.83 & 0.80 \\
\pDecide\ diagnosis choice & 0.527$^\dagger$ & -- & 0.93 & -- \\
\pRoute\,\pDecide\ stop gate, test menu and diagnosis choice & 0.520$^\dagger$ & \best{0.450} & 0.74 & 0.86 \\
\pRoute\,\pDecide\,\pCheck\ all plug-ins (adds judge, differential ranking, image gate) & \best{0.450} & 0.479$^\dagger$ & \up{0.75} & \up{0.68} \\
\bottomrule
\end{tabular}
\par\smallskip\begin{minipage}{0.92\textwidth}\raggedright\scriptsize $^\dagger$Scenarios that completed before the spending limit: 74 and 50 of
120 for the two \mantab\ configurations, 92 and 96 for the two \mantas\ configurations. $^\ddagger$The \mantas\ series has its own base run.\end{minipage}}
\caption{\textbf{AgentClinic.} A doctor LLM has 20 turns to question a patient LLM, order tests from a measurement LLM and declare a diagnosis,
which a moderator LLM compares with the answer. Red: the decisions that \manta\ takes over. Table: diagnostic accuracy by the moderator on 120 NEJM
image scenarios, and GPT-4o cost per scenario relative to the unmodified framework (\$0.119).}
\label{fig:agentclinic}
\end{figure}

\pRoute\ \textbf{Stop gate and test menu.} From the third turn \manta\ reads a newest-first digest of the dialogue and decides whether the doctor
is ready to diagnose or stuck (the simulation's own ``final question'' instruction is then appended), and whether to order a test, which is then
requested by its name from a 73-item catalogue without an LLM call. \pDecide\ \textbf{Diagnosis choice.} When the doctor declares a diagnosis,
\manta\ chooses among the five options the NEJM case publishes (plus ``none''), reading the image and the dialogue; its pick replaces the doctor's
free-text diagnosis when its probability is $\ge 0.5$. \pCheck\ \textbf{Correctness judge.} \manta\ scores ``same disease?'' next to the
moderator; it agrees with the moderator within two points in every configuration. The full configuration adds a differential-ranking step on the doctor's
proposal and an image-on-request gate; with \mantas, the differential ranking on top of the stop gate and diagnosis choice gave 0.425, no better
than without it.

On image cases the gain comes from one place: GPT-4o rarely names the NEJM diagnosis correctly in free text, and \manta\ choosing among the
published options from the same image and dialogue triples the accuracy (0.16 to 0.45--0.53 at both sizes). The stop gate and test menu add
little accuracy on their own but shorten the dialogues, so the combinations keep the gain at three quarters of the cost. \mantas\ loses nothing
here: its stop gate with diagnosis choice matches the \mantab\ figures, as expected for a five-way choice with the image in view. Two caveats
remain: the stop gate's prompts are truncated at 4,096 tokens on long dialogues with the image (196 of about 1,800 requests in the full
configuration), and the moderator is gpt-4o-mini, identical across configurations.

\subsection{MARC}\label{app:agentic-marc}

MARC~\citep{shetty2026marc} replaces one large prompt by a fixed chain of three small, prompt-specialised agents (Figure~\ref{fig:marc}): Agent 1
extracts evidence bullets from the input and must not answer; Agent 2 reasons over input and bullets and ends with ``VERDICT = label''; Agent 3
parses the verdict, with a fallback. The prompts are written once by a decomposer model from a task description, and the chain runs on Gemini or
on a local MedGemma-4B. The paper is a design paper without benchmark numbers; it names PubMedQA, MedQA and the triage of chest-CT reports as use
cases. We ran 200 MedQA items and 200 PubMedQA items (142 leakage-clean, reported), with Gemini 2.5 Flash through the metering proxy and
MedGemma-1.5-4B served locally.

\begin{figure}[!htbp]
\centering
\begin{tikzpicture}[x=1cm,y=1cm]
\node[wfin,text width=1.8cm,minimum height=1.15cm]  (i)  at (1.0,0)   {\wft{wfdata}{Input}\\ question, abstract\\ or report};
\node[wfllm,text width=2.5cm,minimum height=1.15cm] (a1) at (4.0,0)   {\wft{slate}{Agent 1}\\ extracts evidence bullets; must not answer};
\node[wfllm,text width=2.7cm,minimum height=1.15cm] (a2) at (7.65,0)  {\wft{slate}{Agent 2}\\ reasons over input and bullets, ends with VERDICT = label};
\node[wfllm,text width=2.2cm,minimum height=1.15cm] (a3) at (11.1,0)  {\wft{slate}{Agent 3}\\ parses the verdict, with a fallback};
\node[wfout,text width=1.6cm,minimum height=1.15cm] (y)  at (14.05,0) {\wft{wfout}{Label}\\ A--D, or\\ yes / no / maybe};
\draw[wfarrow] (i) -- (a1); \draw[wfarrow] (a1) -- (a2); \draw[wfarrow] (a2) -- (a3); \draw[wfarrow] (a3) -- (y);
\node[wfctrl,minimum width=9.6cm] (dc) at (7.55,1.25) {\wft{stone}{Decomposer LLM}\ \ writes the three prompts once per task; backbone Gemini 2.5 Flash or MedGemma-1.5-4B};
\foreach \k in {1,2,3} \draw[wfback] (a\k.north |- dc.south) -- (a\k.north);
\node[wfcall=3.8cm,anchor=north] (c1) at (4.7,-1.3)  {\textbf{Verdict with LLM fallback.} after Agent 1, \manta\ chooses the verdict from the input and the bullets; at $P\ge 0.7$ Agents 2 and 3 are skipped};
\node[wfcall=3.4cm,anchor=north] (c2) at (10.2,-1.3) {\textbf{Verdict verifier.} \manta\ reads Agent 2's analysis and states the verdict it supports, replacing the parser};
\draw[wfleader] (a1.south east) -- (a1.south east |- c1.north);
\draw[wfleader] (a3.south west) -- (a3.south west |- c2.north);
\wfplug{(a1.south east)}{\iconDecide}
\wfplug{(a3.south west)}{\iconCheck}
\end{tikzpicture}
\par\vspace{10pt}
{\footnotesize\sffamily
\begin{tabular}{@{}l l cc c c@{}}
\toprule
setting & configuration & \mantab & \mantas & LLM calls & Gemini cost \\
\midrule
Gemini, MedQA (200) & base: Agents 1 $\to$ 2 $\to$ 3 & 0.900 & 0.900 & 1.00 & 1.00 \\
 & \pDecide\ verdict with LLM fallback & \best{0.935} & 0.880 & \up{0.38--0.46} & \up{0.43} \\
 & \manta\ alone, no agents & 0.885 & 0.730 & 0 & 0 \\
\addlinespace
Gemini, PubMedQA (142) & base: Agents 1 $\to$ 2 $\to$ 3 & 0.704 & 0.704 & 1.00 & 1.00 \\
 & \pDecide\ verdict with LLM fallback & 0.782 & \best{0.810} & \up{0.38--0.46} & \up{0.54} \\
 & \manta\ alone, no agents & \best{0.831} & 0.803 & 0 & 0 \\
\addlinespace
MedGemma, MedQA (200) & base: Agents 1 $\to$ 2 $\to$ 3 & 0.565 & 0.565 & 1.00 & -- \\
 & \pDecide\ verdict with LLM fallback & \best{0.850} & 0.725 & \up{0.38--0.46} & -- \\
 & \pCheck\ verdict verifier & 0.690 & 0.670 & \up{0.73} & -- \\
 & \manta\ alone, no agents & 0.885 & \best{0.730} & 0 & -- \\
\addlinespace
MedGemma, PubMedQA (142) & base: Agents 1 $\to$ 2 $\to$ 3 & 0.697 & 0.697 & 1.00 & -- \\
 & \pDecide\ verdict with LLM fallback & 0.803 & 0.775 & \up{0.38--0.46} & -- \\
 & \pCheck\ verdict verifier & 0.711 & 0.711 & \up{0.73} & -- \\
 & \manta\ alone, no agents & \best{0.831} & \best{0.803} & 0 & -- \\
\bottomrule
\end{tabular}}
\caption{\textbf{MARC.} A fixed chain of three prompt-specialised agents: evidence extraction, reasoning to a verdict, and parsing. Red: the
decisions that \manta\ takes over. Table: accuracy on MedQA (200) and leakage-clean PubMedQA (142) with Gemini 2.5 Flash and with a local
MedGemma-1.5-4B; LLM calls per item and, for Gemini, cost relative to the unmodified chain (3 calls; \$0.75 and \$0.68 per 200 items).}
\label{fig:marc}
\end{figure}

\pDecide\ \textbf{Verdict with LLM fallback.} After Agent 1, \manta\ answers the task over the input and the bullets. Above 0.7 its answer is
final (one LLM call per item instead of three); below it the chain runs. \pCheck\ \textbf{Verdict verifier.} \manta\ reads Agent 2's analysis and
states the verdict it supports; if confident it replaces Agent 3's parse. \textbf{\manta\ alone} answers from the input without any agent, which
also tests whether Agent 1's bullets help. As a side experiment on the report-triage use case, \manta\ answered ``abnormal?'' and ``follow-up
needed?'' on 500 synthetic healthy chest-CT reports: \mantab\ gave a mean $P(\text{abnormal})$ of 0.02 with none above 0.5, \mantas\ a mean of
0.14 with a few false alarms at 0.5. Two configurations did not help and are omitted: \manta\ logged alongside a chain that always runs (no saving by
construction), and a three-sample self-consistency of Agent 2 with \manta\ as tie-breaker (no gain at twice the cost).

The cascade is the configuration to keep: \manta\ answers the items it is sure about, the chain handles the rest, accuracy rises and the bill roughly
halves. On the weak local backbone the same plug-in adds 28 points on MedQA. \manta\ alone is best on PubMedQA, where the task is a yes/no/maybe
judgement about an abstract, and slightly below the Gemini chain on MedQA. \mantas\ matches \mantab\ on PubMedQA and is 15 points weaker on
MedQA, which is where the fallback matters: the 4B cascade still halves the cost but loses two points to the chain.

\subsection{MedAgent-Pro}\label{app:agentic-medagentpro}

MedAgent-Pro~\citep{wang2025medagentpro} diagnoses from an image by following a plan written once per disease (Figure~\ref{fig:medagentpro}).
For glaucoma on a fundus photograph, the plan segments the optic disc and cup, computes the cup-to-disc ratio, asks GPT-4o to judge three
qualitative indicators (cup enlargement, rim notching, nerve-fibre defects) and reduces each judgement to yes/no, and finally lets GPT-4o propose
weights and a threshold that fuse the indicators into positive / negative. The paper reports a balanced accuracy of 90\,\% on REFUGE2 against
56\,\% for GPT-4o alone. Two things are worth knowing about the released code: the segmentation prompt was placed from the ground-truth mask, and
the reliability check the paper describes is never called. We ran the REFUGE test split (\manta's held-out part of REFUGE), stratified to 200
eyes with all 40 glaucoma cases, with GPT-4o through the proxy, a label-free disc detector for the segmentation prompt instead of the ground
truth, a hand-written three-indicator plan and masks cached across configurations.

\begin{figure}[!htbp]
\centering
\begin{tikzpicture}[x=1cm,y=1cm]
\node[wfin,text width=1.5cm,minimum height=1.25cm]   (im) at (0.9,0)   {\wft{wfdata}{Fundus photo}\\ REFUGE test};
\node[wftool,text width=2.0cm,minimum height=1.25cm] (sg) at (3.3,0)   {\wft{wftool}{Segmentation}\\ optic disc and cup (SAM adapters)};
\node[wftool,text width=1.9cm,minimum height=1.25cm] (cd) at (6.0,0)   {\wft{wftool}{Cup-to-disc ratio}\\ computed from the masks};
\node[wfllm,text width=3.1cm,minimum height=1.25cm]  (in) at (9.2,0)   {\wft{slate}{Three indicators, GPT-4o}\\ judges cup enlargement, rim notching and nerve-fibre defects; reduces each to yes / no};
\node[wfllm,text width=2.0cm,minimum height=1.25cm]  (fu) at (12.55,0) {\wft{slate}{GPT-4o fusion}\\ proposes weights and a threshold};
\node[wfout,text width=1.5cm,minimum height=1.25cm]  (y)  at (15.0,0)  {\wft{wfout}{Glaucoma?}\\ positive / negative};
\draw[wfarrow] (im) -- (sg); \draw[wfarrow] (sg) -- (cd); \draw[wfarrow] (cd) -- (in); \draw[wfarrow] (in) -- (fu); \draw[wfarrow] (fu) -- (y);
\node[wfctrl,minimum width=12.9cm] (pl) at (7.95,1.3) {\wft{stone}{Plan}\ \ written once per disease by GPT-4o with guideline retrieval, then executed step by step for every patient};
\foreach \n in {sg,cd,in,fu} \draw[wfback] (\n.north |- pl.south) -- (\n.north);
\node[wfcall=3.4cm,anchor=north] (c1) at (3.6,-1.4)  {\textbf{Mask reliability check.} \manta\ judges whether each mask is anatomically plausible; unreliable steps are dropped from the fusion};
\node[wfcall=3.6cm,anchor=north] (c2) at (7.5,-1.4)  {\textbf{Indicator reading.} $P(\text{abnormal})$ per indicator from the image, the mask overlays and the ratio, instead of two GPT-4o calls and a yes / no};
\node[wfcall=3.3cm,anchor=north] (c3) at (12.9,-1.4) {\textbf{Evidence fusion.} ``does this patient have glaucoma?'' over the indicator table and the image};
\draw[wfleader] (sg.south east) -- (sg.south east |- c1.north);
\draw[wfleader] (in.south west) -- (in.south west |- c2.north);
\draw[wfleader] (fu.south east) -- (fu.south east |- c3.north);
\wfplug{(sg.south east)}{\iconCheck}
\wfplug{(in.south west)}{\iconRead}
\wfplug{(fu.south east)}{\iconDecide}
\end{tikzpicture}
\par\vspace{10pt}
{\footnotesize\sffamily
\begin{adjustbox}{max width=\textwidth}\begin{tabular}{@{}l cc cc c@{}}
\toprule
 & \multicolumn{2}{c}{balanced accuracy} & \multicolumn{2}{c}{AUROC} & GPT-4o calls \\ \cmidrule(lr){2-3}\cmidrule(lr){4-5}
configuration & \mantab & \mantas & \mantab & \mantas & both sizes \\
\midrule
base: GPT-4o indicators and GPT-4o fusion & 0.581 & 0.581 & 0.643 & 0.643 & 1.00 \\
GPT-4o on the image alone & 0.512 & 0.512 & 0.562 & 0.562 & 0.14 \\
\pDecide\ evidence fusion & 0.659 & -- & 0.667 & -- & 0.86 \\
\pRead\,\pDecide\ indicator reading and fusion & 0.666 & 0.625 & 0.660 & 0.623 & \up{0} \\
\pRead\,\pDecide\,\pCheck\ $+$ mask reliability check & 0.744 & \best{0.756} & 0.788 & \best{0.824} & \up{0} \\
\midrule
\manta\ alone, from the photograph, no agent & \best{0.838} & 0.800 & \best{0.916} & 0.913 & 0 \\
\bottomrule
\end{tabular}\end{adjustbox}}
\caption{\textbf{MedAgent-Pro.} A plan written once per disease segments the optic disc and cup, computes the cup-to-disc ratio, has GPT-4o judge
three qualitative indicators and fuses them with GPT-4o-proposed weights into a diagnosis. Red: the decisions that \manta\ takes over. Table:
balanced accuracy and AUROC on 200 REFUGE test eyes (40 glaucoma); GPT-4o calls per eye relative to the unmodified pipeline (7).}
\label{fig:medagentpro}
\end{figure}

\pRead\ \textbf{Indicator reading.} For each of the three qualitative indicators, \manta\ returns the probability that it is abnormal, and an
evidence grade, from the image, the mask overlays and the measurements; the fusion step accepts the probability directly, instead of two GPT-4o calls and a yes/no.
\pDecide\ \textbf{Evidence fusion.} \manta\ answers the final question over the indicator table and the image; its probability is the score.
\pCheck\ \textbf{Mask reliability check.} After the segmentation and ratio steps, \manta\ judges whether the mask is anatomically plausible;
unreliable steps are dropped from the fusion instead of halting the case. \textbf{\manta\ alone} makes one call on the fundus photograph, with
GPT-4o on the image alone as the matching baseline.

The GPT-4o pipeline over-calls glaucoma (sensitivity 0.88, specificity 0.29) and GPT-4o alone almost never calls it (sensitivity 0.03); \manta\
replaces every GPT-4o step with a gain, the reliability check restores specificity, and \manta's own look at the photograph is the best classifier
by far, thirty times faster than the pipeline (0.3 against 9.5\,s per eye). \mantas\ holds up at every step (0.756 balanced accuracy with the
full pipeline, 0.800 from the image alone).

\subsection{ClinSeekAgent}\label{app:agentic-clinseek}

ClinSeekAgent~\citep{wu2026clinseekagent} answers questions about an ICU patient (next diagnoses, procedures, abnormal labs, cultures, transfers)
by searching the patient's MIMIC-IV record with tools instead of reading a curated summary (Figure~\ref{fig:clinseek}). A single function-calling
loop of up to 200 rounds chooses among 16 record tools (schema, time-window and keyword retrieval, SQL, candidate lookup, think, finish); the
record view can reach 100k to 250k tokens, and the answer is a list of strings scored by set-F1. The paper's agent is a distilled 35B
mixture-of-experts model (ClinSeek-35B-A3B), and the reported gain of agentic search over a curated input is about two F1 points. We ran 150
AgentEHR questions (30 per task) with the paper's agent served locally at a 118k-token context and the record tools on CPU; because the data are
MIMIC-IV, everything ran locally.

\begin{figure}[!htbp]
\centering
\begin{tikzpicture}[x=1cm,y=1cm]
\node[wfin,text width=2.0cm]   (q) at (1.1,0)   {\wft{wfdata}{Question}\\ ICU patient and time, e.g.\ ``next diagnoses?''};
\node[wfllm,text width=2.7cm]  (a) at (4.55,0)  {\wft{slate}{ClinSeek-35B-A3B agent}\\ function calling: which tool next, or finish; up to 200 rounds};
\node[wftool,text width=3.6cm] (t) at (9.05,0)  {\wft{wftool}{16 record tools}\\ schema, time-window and keyword retrieval, SQL, candidate lookup, think; MIMIC-IV record, local};
\node[wfout,text width=2.0cm]  (y) at (14.4,0)  {\wft{wfout}{Answer list}\\ scored by set-F1 against the record};
\draw[wfarrow] (q) -- (a);
\draw[wfarrow] ([yshift=0.25cm]a.east) -- node[wflab,above]{tool call} ([yshift=0.25cm]t.west);
\draw[wfback]  ([yshift=-0.25cm]t.west) -- node[wflab,below,text width=1.2cm,align=center]{results, up to 100k characters} ([yshift=-0.25cm]a.east);
\draw[wfarrow] (a.north) -- ++(0,0.5) -| node[wflab,pos=0.25,above]{finish} (y.north);
\node[wfcall=3.8cm,anchor=north] (c1) at (3.3,-1.4)  {\textbf{Stop gate.} from a digest of the last eight tool calls \manta\ answers ``is the evidence sufficient?''; two confident answers in a row leave only finish};
\node[wfcall=3.3cm,anchor=north] (c2) at (9.5,-1.4)  {\textbf{Tool-family restriction.} the next round's tool list is cut to the two families \manta\ ranks highest};
\node[wfcall=3.4cm,anchor=north] (c3) at (13.6,-1.4) {\textbf{Answer re-ranking.} at finish, candidates with $P\ge 0.9$ are added and agent items with $P\le 0.1$ removed};
\draw[wfleader] (a.south west) -- (a.south west |- c1.north);
\draw[wfleader] (t.south east) -- (t.south east |- c2.north);
\draw[wfleader] (y.south west) -- (y.south west |- c3.north);
\wfplug{(a.south west)}{\iconRoute}
\wfplug{(t.south east)}{\iconRoute}
\wfplug{(y.south west)}{\iconRank}
\end{tikzpicture}
\par\vspace{10pt}
{\footnotesize\sffamily
\begin{tabular}{@{}l cc cc@{}}
\toprule
 & \multicolumn{2}{c}{F1} & \multicolumn{2}{c}{LLM work} \\ \cmidrule(lr){2-3}\cmidrule(lr){4-5}
configuration & \mantab & \mantas & calls & tokens \\
\midrule
base: ClinSeek-35B-A3B agent & 0.319 & 0.319 & 1.00 & 1.00 \\
\pRoute\ stop gate & 0.348 & 0.341 & 0.99 & 0.99 \\
\pRoute\ stop gate and tool-family restriction & 0.330 & 0.334 & 0.98 & 0.94 \\
\pRank\ answer re-ranking & 0.336 & 0.339 & 0.99 & 0.99 \\
\pRoute\,\pRank\ all three & 0.327 & 0.331 & 0.96 & 0.91 \\
\bottomrule
\end{tabular}}
\caption{\textbf{ClinSeekAgent.} A 35B agent searches a patient's MIMIC-IV record with 16 tools in a loop of up to 200 rounds and returns a list
of answers. Red: the decisions that \manta\ takes over. Table: F1 averaged over the five tasks on 150 questions; agent calls and prompt tokens per
question relative to the unmodified agent (10.4 calls, 176k tokens). None of the differences exceeds the noise of 150 questions.}
\label{fig:clinseek}
\end{figure}

\pRoute\ \textbf{Stop gate.} Before each round from the third, \manta\ reads a digest of the search so far (task, counters, the last eight tool
calls with 300-character results) and answers sufficiency, next tool family and evidence quality; at $P \ge 0.9$ on two consecutive rounds the
agent is offered only the finish tool. \pRoute\ \textbf{Tool-family restriction.} With the same request, the tool list of the next round is
reduced to the two families \manta\ ranks highest. \pRank\ \textbf{Answer re-ranking.} At finish, \manta\ scores each candidate answer;
candidates above 0.9 are added and agent items below 0.1 removed.

None of the plug-ins changes this framework: F1 moves by one to three points in both directions across tasks, the agent still uses about ten
rounds and sixty tool calls per question, and 150 questions cannot separate the configurations. The stop gate fires rarely because the agent's own evidence
is seldom judged sufficient at 0.9 twice in a row, and the answers are open-vocabulary lists where re-ranking has little to add. We report
ClinSeekAgent as a negative result: for long-horizon search over a record far above \manta's context, a gate on a digest is not enough to change
the agent's behaviour.

\subsection{SPARK}\label{app:agentic-spark}

SPARK~\citep{spark2026} is a research-time pipeline rather than a clinical agent (Figure~\ref{fig:spark}): LLM crews generate hypotheses about
what to measure in H\&E and multiplex pathology images, review them, reject duplicates against a growing idea database, refine the feasible ones,
write and test the code that computes the proposed parameters, and hand the parameters to a non-LLM survival analysis on more than 5,400
patients. No image reaches an LLM; the decisions are all made on text. The published run cost about 4,000 EUR of API calls, most of it in the
duplicate detector, which scores every new idea against every ten-idea chunk of the database on a 0 to 10 scale. We did not re-run the pipeline;
instead, we replayed its decisions on the released idea databases: 3,000 idea pairs (300 ideas $\times$ 10 candidates) and 1,170 ideas with
review labels, scored by both \manta\ sizes and, as the reference, by the paper's reviewer prompt on a reasoning model (gpt-5-mini standing in
for o3-mini), with a PubMedBERT cosine similarity as the embedding baseline the authors compare against.

\begin{figure}[!htbp]
\centering
\begin{tikzpicture}[x=1cm,y=1cm]
\node[wfllm,text width=2.2cm,minimum height=1.2cm]  (s1) at (1.19,0)  {\wft{slate}{Idea generation}\\ o1 crew; ten ideas per cycle};
\node[wfllm,text width=2.2cm,minimum height=1.2cm]  (s2) at (3.91,0)  {\wft{slate}{Review}\\ o3-mini: reject? which rule?};
\node[wfllm,text width=2.2cm,minimum height=1.2cm]  (s3) at (6.64,0)  {\wft{slate}{Duplicate\\ check}\\ o3-mini: 0--10 per pair, every ten-idea chunk};
\node[wfllm,text width=2.2cm,minimum height=1.2cm]  (s4) at (9.36,0)  {\wft{slate}{Refinement}\\ feasible? steps};
\node[wfllm,text width=2.2cm,minimum height=1.2cm]  (s5) at (12.09,0) {\wft{slate}{Coding and test}\\ parameter code, run on one TCGA case};
\node[wftool,text width=2.2cm,minimum height=1.2cm] (s6) at (14.81,0) {\wft{wftool}{Survival analysis}\\ Cox and KM on 5,400 patients; no LLM};
\foreach \a/\b in {s1/s2,s2/s3,s3/s4,s4/s5,s5/s6} \draw[wfarrow] (\a) -- (\b);
\node[wfin,text width=2.0cm,minimum height=0.7cm] (db) at (6.64,-1.5) {\wft{wfdata}{Idea database}\\ grows with every run};
\draw[wfback] (db.north) -- (s3.south);
\draw[wfback] (s4.south) |- (db.east);
\node[wfcall=3.0cm,anchor=south] (c1) at (2.6,1.2)  {\textbf{Review.} reject this idea? which of the four rules does it violate?};
\node[wfcall=3.4cm,anchor=south] (c2) at (7.2,1.2)  {\textbf{Duplicate scoring.} ten pairs per request; five similarity levels per pair and ``any duplicate?''};
\node[wfcall=3.0cm,anchor=south] (c3) at (11.2,1.2) {\textbf{Feasibility gate.} feasible? plus a complexity score, in the same request};
\draw[wfleader] (s2.north west) -- (s2.north west |- c1.south);
\draw[wfleader] (s3.north east) -- (s3.north east |- c2.south);
\draw[wfleader] (s4.north east) -- (s4.north east |- c3.south);
\wfplug{(s2.north west)}{\iconCheck}
\wfplug{(s3.north east)}{\iconCheck}
\wfplug{(s4.north east)}{\iconCheck}
\end{tikzpicture}
\par\vspace{10pt}
{\footnotesize\sffamily
\begin{adjustbox}{max width=\textwidth}\begin{tabular}{@{}l l cc c@{}}
\toprule
decision & agreement with the reasoning-model reviewer & \mantab & \mantas & embedding baseline \\
\midrule
\pCheck\ duplicate scoring (3,000 pairs) & Spearman with the 0--10 similarity & \best{0.89} & 0.83 & 0.72 \\
 & AUROC against the ``duplicate'' call & \best{0.80} & 0.78 & 0.55 \\
\pCheck\ review (1,170 ideas) & AUROC, reject / accept & \best{0.95} & 0.85 & -- \\
\pCheck\ feasibility gate (1,772 ideas) & Spearman with the generator's complexity estimate & \best{0.73} & 0.69 & -- \\
\bottomrule
\end{tabular}\end{adjustbox}}
\caption{\textbf{SPARK.} LLM crews generate, review, de-duplicate, refine and implement hypotheses about pathology images, and a non-LLM survival
analysis tests them. Red: the decisions that \manta\ takes over, evaluated as a replay on the released idea databases. Table: agreement of \manta\
with the reasoning-model reviewer, and the embedding baseline used by the authors. The reference labels cost \$2.17; \manta\ scores ten pairs in
0.49\,s (27B) or 0.16\,s (4B).}
\label{fig:spark}
\end{figure}

\pCheck\ \textbf{Duplicate scoring.} The reviewer's 0--10 similarity becomes a five-level score per pair plus an ``any duplicate?'' question, ten
pairs per request. \pCheck\ \textbf{Review.} ``Reject this idea?'' and which of four rules it violates. \pCheck\ \textbf{Feasibility gate.}
``Feasible?'' and a complexity score, the gate the paper describes and the code does not enforce.

The two decisions that dominate SPARK's bill are reproduced by \manta\ at zero API cost and sub-second latency: the duplicate scores correlate
with the reasoning model's at 0.89 (the embedding method the authors compare against reaches 0.72), and the accept/reject decision is recovered
with an AUROC of 0.95. \manta's absolute duplicate scores sit lower than the reviewer's, so a threshold must be set on \manta's own scale rather
than carried over from the prompt. \mantas\ keeps most of the duplicate agreement (0.83) but loses more on the accept/reject decision (AUROC 0.85
against 0.95): judging whether an idea violates the study's rules is a knowledge-heavy text decision, where the larger model is worth its cost.
The generation steps (idea text, code) remain LLM work.

\end{document}